\documentclass{article}
\usepackage{microtype}
\usepackage{graphicx}
\usepackage{booktabs}
\usepackage{amsmath,amssymb,amsthm}
\usepackage{hyperref}
\usepackage[preprint]{icml2026}
\hypersetup{hidelinks,pdftitle={Rethinking World Models: Turning Intermediate Results into Premises},pdfauthor={Mohan Liu},pdfsubject={Visual world models}}
\icmltitlerunning{Rethinking World Models: Turning Intermediate Results into Premises}
\newtheorem{proposition}{Proposition}
\newtheorem{lemma}{Lemma}
\theoremstyle{definition}
\newtheorem{definition}{Definition}
\newcommand{\sg}{\operatorname{sg}}
\newcommand{\mse}{\operatorname{MSE}}
\newcommand{\hold}{L_{\mathrm{hold}}}
\newcommand{\writeerr}{L_{\mathrm{write}}}
\begin{document}
\twocolumn[
\icmltitle{Rethinking World Models: Turning Intermediate Results into Premises}
\begin{icmlauthorlist}
  \icmlauthor{Mohan Liu}{hit}
\end{icmlauthorlist}
\icmlaffiliation{hit}{Harbin Institute of Technology, Harbin, China}
\icmlcorrespondingauthor{Mohan Liu}{2025210693@stu.hit.edu.cn}

\icmlkeywords{world models, intermediate representations, recursive reasoning, model predictive control}
\vskip 0.3in
]
\printAffiliationsAndNotice{}
\begin{abstract}
We ask how a neural network should organize its computation, and use this question to examine the design of world models. We propose an ideal state machine that can discover and evaluate intermediate propositions or representations on its own. We then train a neural network to approximate this machine directly. With about one tenth as many parameters as LeWM (1.8M versus 18M) and just one epoch of training, our model improves mean success on the generalization sets of four visual control tasks by 16.25 percentage points. Fitting the state machine to LeWM's representations also substantially improves planning on Push-T. Experiments that intervene on the intermediate propositions show that the machine makes use of what it generates.
\end{abstract}

{\raggedright\noindent\textbf{Source code}\par\noindent\scriptsize\href{https://github.com/3800656636/rethinking-world-models}{\texttt{github.com/3800656636/rethinking-world-models}}\par}

\section{Introduction}

A world model learns how an environment evolves so that an agent can predict future states internally and use those predictions to plan and make decisions. Neural world models have made considerable progress in visual prediction, robot control, and reinforcement learning \citep{r1,r2,r3,r4}. Yet a neural network typically carries out a forward pass through a fixed structure. The structure of the network and the resources available to it limit how much reasoning it can perform in a single pass. For a complex prediction, one pass may be insufficient to organize and use the information at hand.

Can we increase the expressive power of a network by changing how it organizes computation while keeping its parameter count fixed? Recurrence, weight sharing, and feedback through continuous representations allow networks to reuse earlier results \citep{r5,r6,r25}. We turn our attention to the intermediate results themselves. Does a proposition generated by the network help it reason further? How much should the network trust it? When memory is limited, which of the existing propositions should it retain, compress, or update?

We propose a \emph{state machine}, a general framework for computation through recursive use of propositions. The machine generates, evaluates, compresses, and reuses intermediate propositions. By sharing parameters across rounds, it can carry out a sequence of inferences with a fixed number of parameters and a finite memory. We first describe an ideal state machine and then show how to approximate it with a neural network.

Intermediate propositions rarely come with labels. We propose to supervise their value through the improvement they bring to a later prediction. Even if we cannot specify what a correct intermediate proposition should be, we can observe whether the prediction improves when the machine incorporates it. The same training data can thus teach the network how to generate propositions and how to update them.

We apply the state machine to visual world models. It learns dynamics from offline observations and actions and plans by model predictive control in latent space. With approximately 1.8M parameters and one epoch of training, it achieves a mean success rate of 82.00\% across four generalization sets, 16.25 percentage points above LeWM's 65.75\%. In a separate, parameter-matched Push-T experiment with shared LeWM representations, success rises from 76\% to a peak of 88\%.

To understand the computation inside the machine, we follow its propositions through successive rounds and intervene on their content. Mean prediction error falls over the course of recursion. Holding the weights and the number of rounds fixed, both freezing and shuffling the propositions impair prediction and planning.

Our contributions are threefold.
\begin{itemize}
\item We propose a state machine that extends the reasoning a network can perform in one pass by generating intermediate propositions and reusing them as premises.
\item We introduce supervision for proposition value based on downstream improvement. It lets a network learn to generate, evaluate, and update propositions without labels for their content.
\item We instantiate this framework as a visual world model and study its dynamics and decisions through latent-space planning, physical probes, surprise measurements, and interventions on intermediate propositions.
\end{itemize}

\section{Related Work}

\textbf{Visual world models.}
DINO-WM learns dynamics over pretrained visual features \citep{r10,r11}. PLDM learns latent dynamics from reward-free offline trajectories and plans in latent space \citep{r12}. LeWorldModel (LeWM) learns directly from pixels by combining next-embedding prediction with a distributional regularizer \citep{r13,r14}. Within latent-space prediction and planning, we study how the predictor can generate and use intermediate conditions of its own.

\textbf{Recursive computation.}
Transformers use attention to organize information across positions \citep{r15}. Autoregressive generation appends each output to the context. The Universal Transformer repeatedly applies the same transformation across depth to update the representation at each position \citep{r5}. Our state machine applies shared computation repeatedly within a single world step and distinguishes feedback within that step from memory carried across steps.

Prior work on depth has examined adaptive halting \citep{r16}, the effect of additional iterations on problem solving \citep{r17}, and equilibria of shared transformations \citep{r18}. Work on memory has studied differentiable reads and writes, repeated reads \citep{r19,r20}, and the compression and transfer of information across sequences \citep{r21,r22}.

\textbf{Reasoning in continuous space.}
Coconut feeds the last hidden state of a language model back as its next input embedding, allowing reasoning to continue in continuous space \citep{r25}. We ask a related question. When even the intermediate text is absent from the training data, how can a machine learn which representations to keep? We compare the effects of a memory update on a later prediction and learn a writing strategy from the difference.

\section{From Intermediate Conditions to a State Machine}

\subsection{Multi-step reasoning with shared parameters}

A neural network can approximate continuous functions on compact sets to arbitrary accuracy under the conditions of the universal approximation theorem \citep{r26}. The networks we actually use have finite depth and width. Can a network go beyond the approximation it can achieve in one forward pass without increasing either?

Suppose we are given $M_0=\{A,B,C,D,E\}$ and seek $P$. If the network can first derive $F$, then use $F$ to derive $G$, it can organize a complex mapping as a series of local inferences.
\[
 M_0\to F,\quad (M_0,F)\to G,\quad (M_0,F,G)\to P.
\]
Each inference invokes the same network. Recursion changes the conditions under which the next computation takes place. Weight sharing lets additional rounds extend the depth of the computation.

\subsection{Reading, generating, comparing, and compressing}

We want to construct a machine that can generate intermediate conditions and use them on its own. We begin with three components.

\textbf{(1) Reader.} The reader takes the input data and selects and organizes information from the available conditions that can help derive the target proposition $P$.

\textbf{(2) Generator.} Given the input and the conditions supplied by the reader, the generator produces a new intermediate proposition together with its current prediction of $P$.

\textbf{(3) Comparator.} The comparator evaluates the new proposition by comparing the results of subsequent inferences with and without it. This comparison informs whether, and to what extent, the machine should accept the proposition.

At each iteration, the machine reads the available conditions, generates a new proposition, and updates the conditions according to the comparator's evaluation. The updated conditions serve as premises for the next iteration. Appendix~\ref{app:finite} establishes when this process can realize a finite derivation.

As the number of iterations grows, so does the number of propositions the machine generates. A network with fixed input width and limited memory cannot store and read the entire history indefinitely. If a more compact proposition conveys the information that several propositions express together, the machine can take it as a premise without repeating the computation that established it. This motivates a fourth component.

\textbf{(4) Compressor.} The compressor turns one or more existing propositions into a more compact representation. It aims to preserve their use in later inferences while making room for new propositions. Ideally, the compressed representation serves the same or nearly the same function in subsequent computation (Appendix~\ref{app:compress}).

\begin{figure}[t]\centering
\includegraphics[width=.91\linewidth]{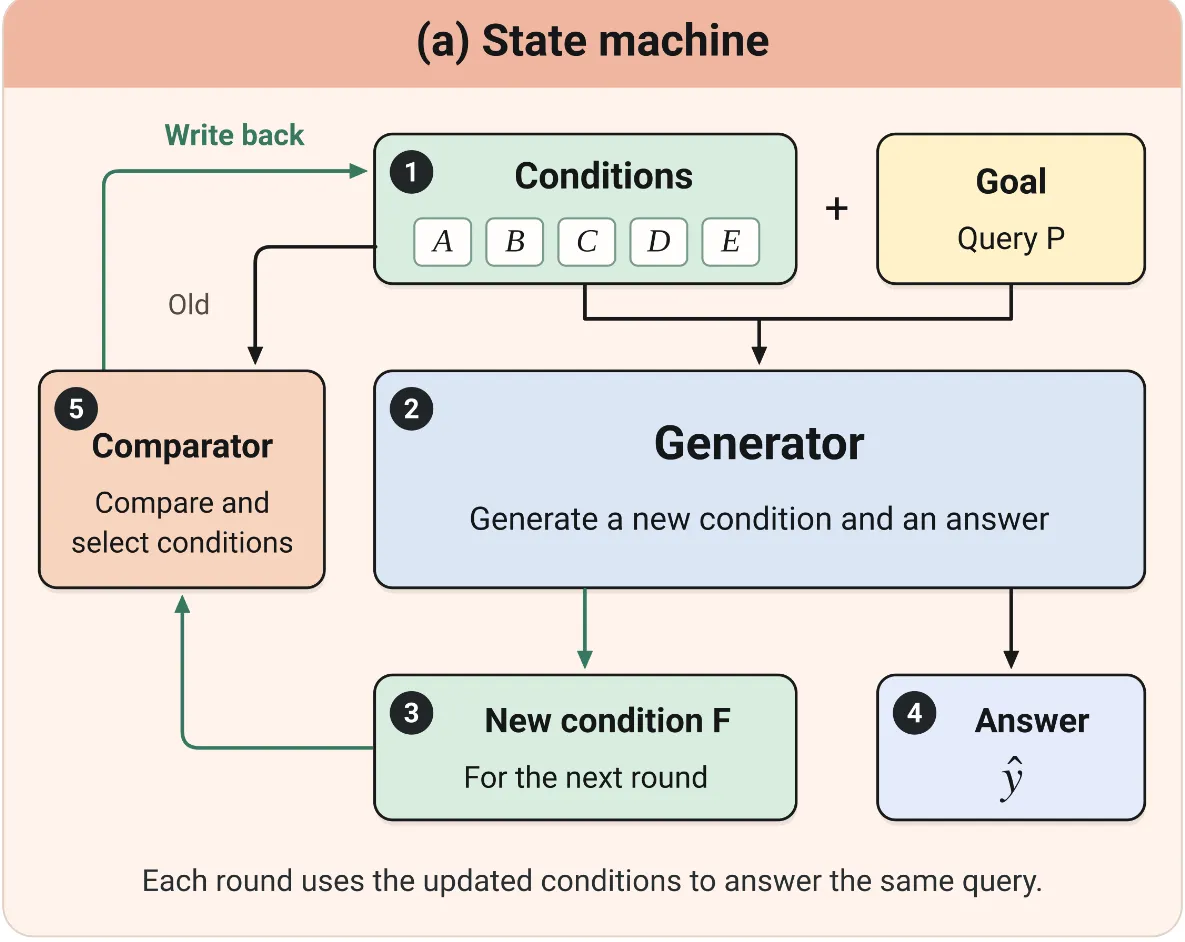}
\caption{One iteration of the state machine. The generator produces a candidate answer and a new condition. The comparator informs how the machine updates its conditions.}\label{fig:machine}\end{figure}

We call the resulting recursive machine a \emph{state machine} and the space in which it maintains these conditions the \emph{proposition space}, denoted by $M$ (Figure~\ref{fig:machine}). A proposition can be an intermediate conclusion in natural language, a mathematical expression, or a representation or regularity learned by the network that a human cannot interpret directly.

\subsection{From language supervision to proposition supervision}
\label{sec:supervision}

We can view an autoregressive language model as a state machine that carries intermediate propositions in text. Appendix~\ref{app:language} makes this correspondence precise. Each new token becomes an input condition. The same network can read and reuse earlier conclusions as generation proceeds. Increasing the generation length gives the model more occasions to reason with a fixed set of parameters.

To communicate an intermediate proposition through text, the network maps an internal continuous representation to discrete tokens and maps those tokens back into a continuous space on a later pass. Must a representation the network has already formed pass through human-readable text before the network can use it again?

In the general state machine, we can pass a continuous representation directly to the next round as a new proposition. The network can determine both its content and how to represent it.

Text, however, provides language models with something of great value for learning. People have recorded many of the intermediate steps they took to get from a set of conditions to a conclusion.
\[
 X\to q_1\to q_2\to\cdots\to q_n\to P.
\]
When the full derivation appears in text, every valid prediction position supplies supervision. Even without an explicit account of why a particular proposition helps, next-token prediction gives the network an opportunity to learn how people generate and use such propositions \citep{r23,r24}.

Many problems lack a comparable record. Consider predicting the motion of an object. We can observe its current state, the external action, and the state that follows. We usually have no record of what a neural network should derive along the way.
\[
 X\to\underbrace{q_1\to q_2\to\cdots\to q_n}_{\text{no direct supervision}}\to P.
\]
We know $X$ and $P$. Even a person who understands the solution may be unable to supply the $q_i$ in a form suited to a network that chooses its own representations.

We therefore supervise propositions through the results of later inferences. We may not know what a correct proposition looks like, but we can ask whether introducing it brings the machine closer to its goal.

Suppose $M_t=\{A,B,C,D,E\}$. The generator uses the current world $W_t$ and these conditions to produce a new proposition $F$ and a prediction $\hat W_{t+1}$. We omit actions for simplicity.
\[
 (F,\hat W_{t+1})=G_\theta(M_t,W_t).
\]
If the proposition space is full, writing $F$ requires giving up a condition, say $A$. We can construct two alternatives.
\[
\begin{aligned}
 M_{\rm hold}&=\{A,B,C,D,E\},\\
 M_{\rm write}&=\{B,C,D,E,F\}.
\end{aligned}
\]
We run the next inference from each alternative, holding $\hat W_{t+1}$, all subsequent external inputs, and the parameters of the generator fixed. Let $\hold$ and $\writeerr$ be the resulting errors against the same observed future. We define the value of this update as the reduction in downstream prediction error.
\[
 \boxed{V(A\to F\mid M_t)=\hold-\writeerr}
\]
A positive value means that replacing $A$ with $F$ improves the next prediction. Value depends on context. The same proposition can have very different values in different proposition spaces. A previously important proposition may lose its use as the other conditions change (Proposition~\ref{prop:value}, Appendix~\ref{app:value}).

Continuous representations also allow the machine to decide how much of a proposition to accept. For example, relative improvement can guide the write strength.
\[
 g_{\rm rel}=\operatorname{clip}\left(\frac{\hold-\writeerr}{\hold+\epsilon},0,1\right).
\]
This example compares two choices. In the implemented model, the machine separately controls how much it retains, compresses, and writes. By comparing the downstream effects of different updates, it can learn how to evaluate and use its own propositions even when none have direct annotations (Sections~\ref{sec:memory} and~\ref{sec:loss}).

\section{Implementing and Training the World Model}

We use a neural network to approximate the state machine of Section~3 and apply it to visual world modeling. Learning is entirely offline and reward-free. Given observations $o_{1:T}$ and actions $a_{1:T-1}$, we seek to learn the dynamics of the environment and to use the resulting model for planning. Training requires neither the task goal nor physical states such as positions, velocities, or joint angles.

\begin{figure*}[t]
\centering
\includegraphics[width=.78\linewidth]{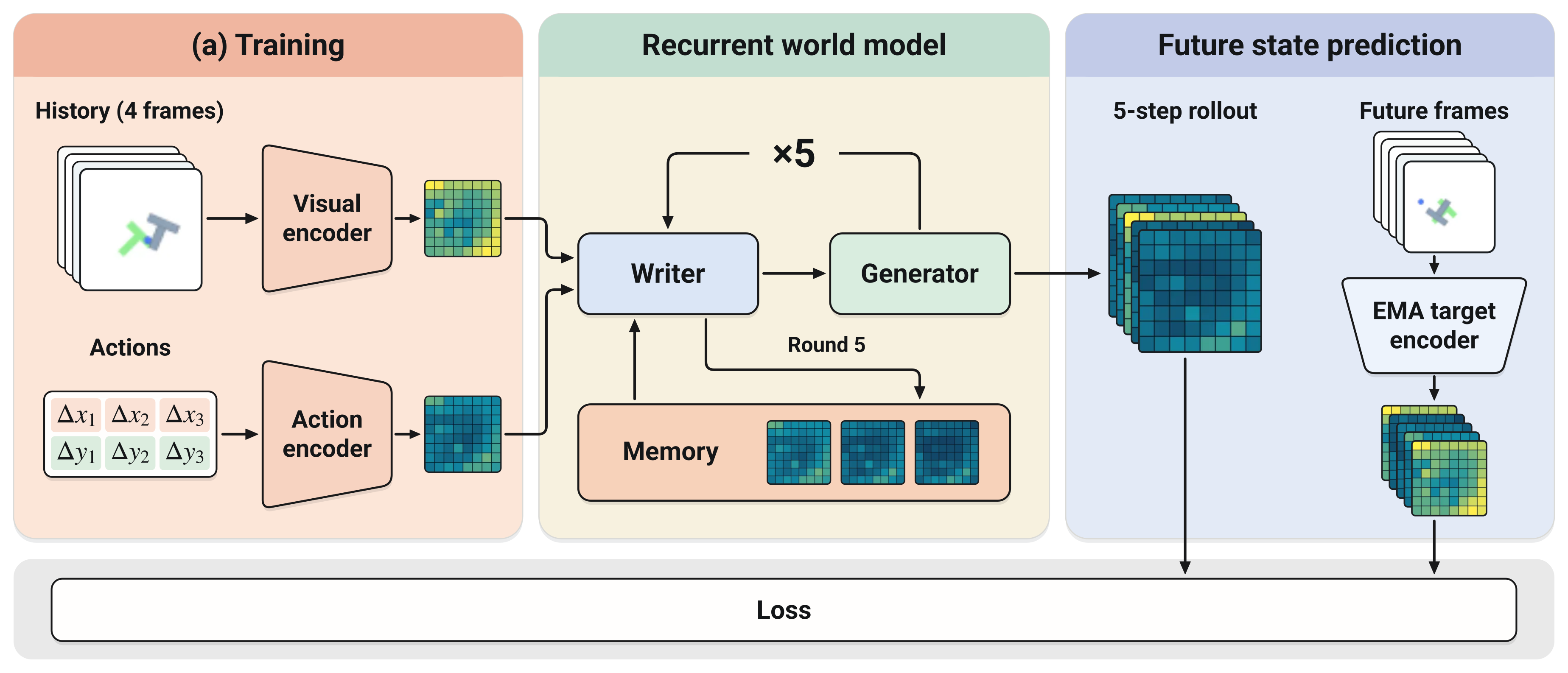}\\[3pt]
\includegraphics[width=.78\linewidth]{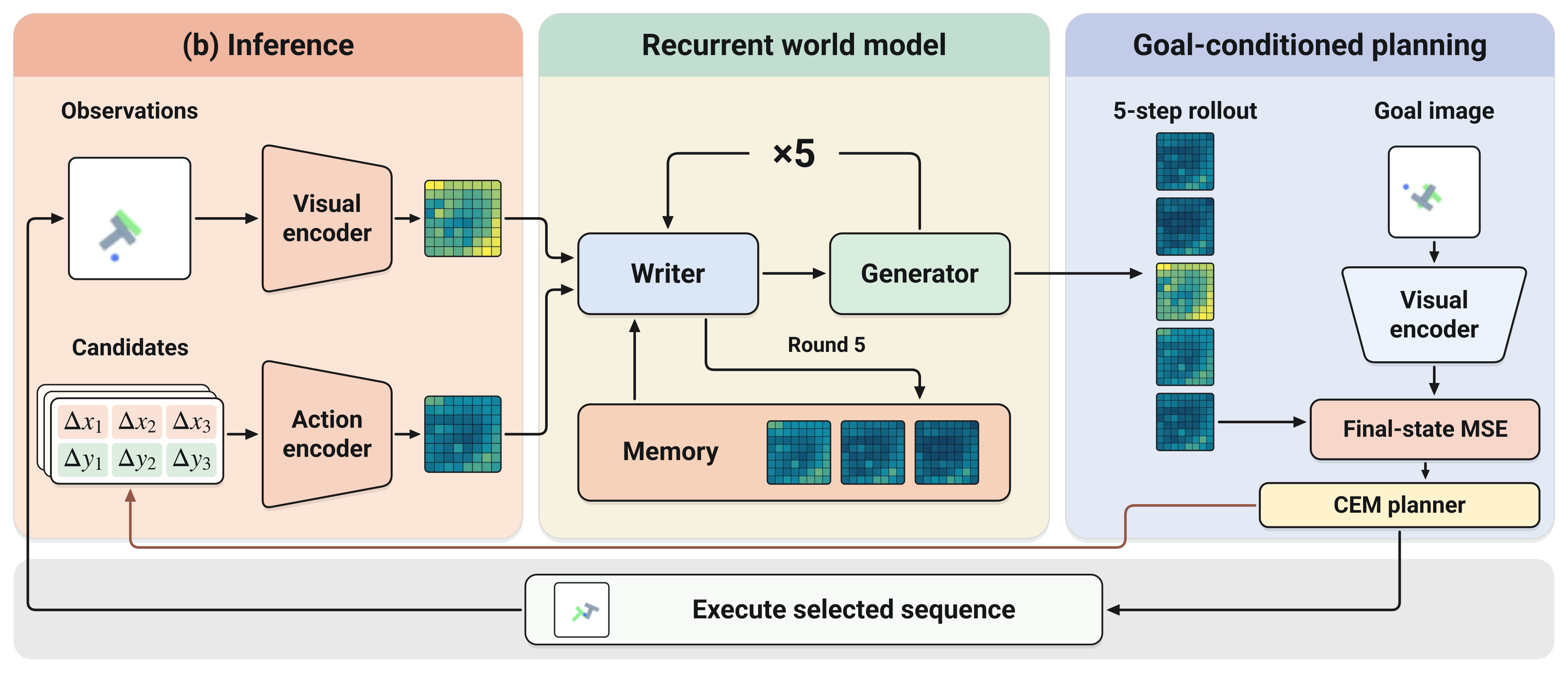}
\caption{A world model based on the state machine. Top, offline training. Bottom, goal-conditioned planning. Five internal rounds produce one world transition. Five transitions form a predicted trajectory.}
\label{fig:system}
\end{figure*}

We use a joint-embedding predictive architecture (JEPA) \citep{r7,r8,r9}. The state machine models the evolution of the world in latent space (Figure~\ref{fig:system}).

\subsection{World prediction with recursive propositions}

Visual and action encoders map the current observation $o_t$ and action $a_t$ to
\[
 Z_t=E_\phi(o_t),\qquad U_t=E_a(a_t).
\]
We preserve the spatial organization of $Z_t$ so that the machine can generate propositions at different locations and exchange information across locations in later rounds. A proposition in the world model takes the form
\[
 P_t=[Z_t,U_t,F_t].
\]
The network generates the content $F_t$ on its own. Retaining $Z_t$ and $U_t$ makes the conditions under which it generated the proposition available when it reuses it. We prescribe no semantics or physical interpretation for $F_t$.

Before making predictions, the machine builds an initial proposition space from the observation history. For each consecutive pair of observed states, it uses the state representation, action, and observed change to generate an observation proposition. It writes these propositions in chronological order.

For prediction, we split the generation process of Section~3 into a proposition generator (the \emph{Writer}) and a world generator (the \emph{Generator}). The Writer produces intermediate propositions. The Generator uses them to predict how the world changes.

Two time indices matter here. \emph{External time} $t$ tracks the evolution of the world. \emph{Internal time} $k$ tracks the rounds of inference devoted to predicting the same future world.

At each round, the Writer reads the current world, the action, the proposition space, and the result of the previous round. The Generator turns the resulting proposition into a candidate change in the world. Both this candidate and the generated content feed back into the next round.
\begin{equation}
\begin{aligned}
 F_t^k&=\operatorname{Writer}(Z_t,U_t,M_t,D_t^{k-1},e_{t,k}),\\
 P_t^k&=[Z_t,U_t,F_t^k],\\
 \Delta Z_t^k&=\operatorname{Generator}(P_t^k),\\
 D_t^k&=[\Delta Z_t^k,U_t,F_t^k].
\end{aligned}
\label{eq:round}
\end{equation}
Here $D_t^0=0$. The encoding $e_{t,k}$ distinguishes the position in the world rollout from progress within the internal recursion. Throughout these rounds, $Z_t$, $U_t$, and $M_t$ remain fixed. All rounds share the same parameters. After $K$ rounds the machine commits a single prediction,
\[
 \boxed{\hat Z_{t+1}=Z_t+\Delta Z_t^K}.
\]
It can thus revise its prediction of the same future state several times before advancing the world once.

\subsection{The proposition space and its update}
\label{sec:memory}

As the machine predicts the future, it keeps generating propositions. How much completed computation it can reuse depends on how it preserves useful information in a finite memory.

We organize $M_t$ into parallel memory groups. Each group can decide how much to retain and how strongly to write. The compressor first reads all groups together and reorganizes their content,
$\widetilde M_t=C_\gamma(M_t)$.
The machine then uses the existing memory, the new proposition, and time information to produce two sets of continuous gates,
\[
 (\alpha_t,\beta_t)=\operatorname{Gate}_\psi(M_t,P_t^K,e_t).
\]
The retention gate $\alpha_t$ determines how much of the old content passes through directly. The write gate $\beta_t$ determines how strongly the machine incorporates the new proposition. For group $i$,
\begin{equation}
\begin{aligned}
 M_{t+1,i}={}&\alpha_{t,i}\odot M_{t,i}\\
 &+(1-\alpha_{t,i})\odot\widetilde M_{t,i}
 +\beta_{t,i}\odot P_t^K.
\end{aligned}
\label{eq:memory}
\end{equation}
One update thus retains, compresses, and writes information. Groups can develop different update strategies, and a single group may update at different strengths across locations.

To support continued use of memory as observations arrive, we vary history length during training. The machine encounters memories that have undergone different numbers of updates. We calibrate the root mean square (RMS) magnitude of long-history memory against that of short-history memory to reduce numerical drift. This allows the machine to accumulate and reuse information within a fixed capacity.

\subsection{World prediction and proposition supervision}
\label{sec:loss}

We use actual future observations to supervise both prediction and memory updates. The first objective asks the machine to predict how the environment evolves. The second asks it to generate and retain propositions that improve later predictions.

\textbf{Prediction loss.}
Given past observations and future actions, the machine predicts $H$ future states autoregressively. Each step uses the preceding predicted representation and the updated proposition space. We minimize the mean squared error relative to representations of actual future observations from a target encoder,
\begin{equation}
 \mathcal L_{\rm pred}=\frac1H\sum_{h=1}^H
 \left\|\hat Z_{t+h}-\sg\big(E_\xi(o_{t+h})\big)\right\|_2^2 .
\end{equation}
Here $\sg$ stops gradients. An exponential moving average of the online encoder parameters updates the target encoder \citep{r27}.

\textbf{Masked prediction loss.}
A trajectory offers another source of supervision. Given its endpoints and the intervening actions, we can ask the machine to infer a state hidden inside the interval. We randomly mask intermediate states and supply representations of both endpoints, actions, and relative times. This task shares the core network with future prediction and uses a separate, temporary proposition space. We denote the reconstruction error by $\mathcal L_{\rm mask}$.

\textbf{Proposition value supervision.}
Following Section~\ref{sec:supervision}, we select a memory update during the rollout and compare keeping the old memory with writing the new one. Both branches start from the same predicted world and receive the same subsequent actions. We measure $\hold$ and $\writeerr$ against the same observed future. To encourage propositions that improve subsequent predictions by a relative margin $m$, we use
\begin{equation}
 \mathcal L_{\rm hinge}=\mathbb E\big[
 \max\{0,\writeerr-(1-m)\sg(\hold)\}\big].
\end{equation}

This comparison assesses an entire update. The groups may require different adjustments. Even an update that helps overall can include individual writes that do not help. We therefore compare the retention and write gates of each group independently.

\textbf{Independent gate supervision.}
For each gate $g_i$, we hold the remaining gates fixed and evaluate both
\[
 g_i^\pm=g_i\pm\delta_i,\qquad \delta_i=g_i(1-g_i).
\]
Let $L_i^+$ and $L_i^-$ be the downstream errors under these two choices. Their difference determines the direction and magnitude of the target adjustment,
\begin{equation}
 g_i^*=g_i+\delta_i\tanh\left(
 \frac{L_i^--L_i^+}{\rho(L_i^-+L_i^+)+\epsilon}\right).
\label{eq:gate}
\end{equation}
The temperature $\rho$ controls sensitivity to error differences. For an interior gate, if increasing the gate improves prediction relative to decreasing it, the target lies above its current value, and conversely. The target stays in $[0,1]$ (Appendix~\ref{app:gates}). The gate network learns the update by minimizing
\[
 \mathcal L_{\rm imitate}=\mse(g,\sg(g^*)).
\]
The comparator has no trainable parameters of its own. During training, subsequent prediction outcomes teach the gate network to evaluate and update propositions. At inference, the machine updates memory using only currently available information. The full objective is
\begin{equation}
\begin{aligned}
 \mathcal L={}&\mathcal L_{\rm pred}+\lambda_1\mathcal L_{\rm mask}\\
 &+\lambda_2\mathcal L_{\rm hinge}+\lambda_3\mathcal L_{\rm imitate}.
\end{aligned}
\end{equation}

On Two-Room, prediction alone achieves 82\% generalization success (Appendix~\ref{app:loss}), and the shared-representation experiment in Section~\ref{sec:ft} uses only next-state MSE.

\subsection{Planning and decision-making in latent space}

After training, we freeze all parameters. Given the current observation $o_t$, memory $M_t$, and goal observation $o_g$, the machine simulates the consequences of candidate action sequences. We seek the sequence whose predicted endpoint lies closest to the goal representation. Writing $\mathbf a=a_{t:t+H-1}$, we solve
\begin{equation}
 \mathbf a^*=\underset{\mathbf a}{\arg\min}\,
 \|\hat Z_{t+H}(\mathbf a)-E_\phi(o_g)\|_2^2.
\end{equation}
We use the cross-entropy method (CEM) \citep{r30}. Each iteration samples sequences from the current distribution, evaluates them with the world model, and updates the distribution using the lowest-cost candidates. All candidates start from the same world and memory. Each maintains its own propositions thereafter.

We use model predictive control (MPC) \citep{r31}. After executing a sequence of actions, the machine observes the environment again, writes the observed changes to memory, and replans. This requires no additional policy or value network.

\subsection{Fine-tuning with shared representations}
\label{sec:ft}

In the preceding setting the visual encoder, action encoder, and state machine train together. Performance reflects both representation learning and dynamics prediction. To study the predictor itself, we also conduct a parameter-matched experiment with shared LeWM representations.

We retain the official visual encoder, action encoder, visual projection head, and prediction projection head. We replace LeWM's dynamics predictor with a state machine that generates propositions, reasons recursively, compresses memory, and learns to update it. Write the LeWM world and action representations as
\[
 Z_t=E_{\rm LeWM}(o_t),\qquad U_t=A_{\rm LeWM}(a_t).
\]
A Transformer first encodes the context of states and actions. The state machine then generates propositions and candidate predictions recursively with shared parameters,
\[
 (\hat R_{t+1},M_{t+1})=\operatorname{SM}_\theta(Z_{\leq t},U_{\leq t},M_t).
\]
The original prediction projection head returns the result to the common space, $\hat Z_{t+1}=P_{\rm LeWM}(\hat R_{t+1})$.

We initialize the predictor from a separately pretrained state machine of matching size. During fine-tuning we freeze every module taken from the official model and update only the new predictor. With the target representation already specified, we use just the next-state prediction error,
\begin{equation}
 \mathcal L_{\rm FT}=\mathbb E_t\left[\|\hat Z_{t+1}-\sg(Z_{t+1})\|_2^2\right].
\end{equation}
The predictors now share the same visual and action representations, prediction targets, and output mapping. We can compare prediction accuracy in a common latent space and the planning performance that follows from it. Appendices~\ref{app:impl} and~\ref{app:data} give the architecture, training settings, and planning protocols.

\section{Experiments}
\subsection{Environments, baselines, and evaluation}

We evaluate the state machine on four visual control tasks. Push-T \citep{r32} requires pushing an object, Two-Room requires spatial navigation, Reacher \citep{r33} requires arm control, and Cube \citep{r34} requires object manipulation.

We construct the original evaluation sets following the LeWM protocol. Some start or goal states come from training trajectories. To evaluate generalization we independently generate 100 new tasks per environment and pair models by task.

We compare LeWM \citep{r13}, PLDM \citep{r12}, GCBC \citep{r35}, GCIQL \citep{r36}, GCIVL \citep{r34}, and random actions. We measure closed-loop success using the same task settings and success criteria for each model.

Our main experiments allow multiple frames of history so that models can use their respective history mechanisms. Some baselines consequently score higher than in the original paper. On Reacher, for instance, LeWM reaches 100\% on the original tasks, compared with the published 86\% \citep[Figure~6]{r13}. The single-frame experiment in Appendix~\ref{app:history} shows how strongly planning on this task depends on history. Appendix~\ref{app:data} details the datasets and evaluation protocol.

\begin{table*}[t]
\caption{Closed-loop success (\%). SM denotes the state machine. E1 and E2 denote training epochs. GCBC uses proprioception on Two-Room. Means weight the environments equally and require all four results.}\label{tab:1}
\centering
\footnotesize\setlength{\tabcolsep}{2pt}
\begin{minipage}[t]{.455\linewidth}\centering (a) Original tasks\par\smallskip
\begin{tabular*}{\linewidth}{@{\extracolsep{\fill}}lrrrr@{}}
\toprule
Model & Push-T & Two-Room & Reacher & Cube \\
\midrule
Random & 8 & 18 & 6 & 46 \\
GCBC & 82 & \textbf{100} & --- & \textbf{98} \\
GCIQL & 59 & \textbf{100} & --- & 94 \\
GCIVL & 73 & \textbf{100} & --- & 90 \\
PLDM & \textbf{98} & 88 & 96 & 60 \\
LeWM & 96 & 84 & \textbf{100} & 78 \\
\midrule
SM E1 & 86 & 99 & 90 & 90 \\
SM E2 & 87 & 99 & 98 & 86 \\
\bottomrule
\end{tabular*}
\end{minipage}\hfill\begin{minipage}[t]{.524\linewidth}\centering (b) Generalization tasks\par\smallskip
\begin{tabular*}{\linewidth}{@{\extracolsep{\fill}}lrrrrr@{}}
\toprule
Model & Push-T & Two-Room & Reacher & Cube & Mean \\
\midrule
Random & 1 & 6 & 12 & 14 & 8.25 \\
GCBC & 12 & 98 & --- & \textbf{93} & --- \\
GCIQL & 14 & \textbf{100} & --- & 83 & --- \\
GCIVL & 29 & 99 & --- & 82 & --- \\
PLDM & 65 & 47 & \textbf{97} & 23 & 58.00 \\
LeWM & \textbf{77} & 48 & \textbf{97} & 41 & 65.75 \\
\midrule
SM E1 & 69 & 84 & 93 & 82 & 82.00 \\
SM E2 & 73 & 87 & 91 & 79 & \textbf{82.50} \\
\bottomrule
\end{tabular*}
\end{minipage}
\end{table*}

\subsection{Main results}
We first evaluate the independently trained state machine. It has approximately 1.8M parameters, about one tenth as many as LeWM by our count of the official Push-T weights (Appendix~\ref{app:frozen}). E1 and E2 denote checkpoints after one and two training epochs.

\begin{figure}[t]\centering
\includegraphics[width=1\linewidth]{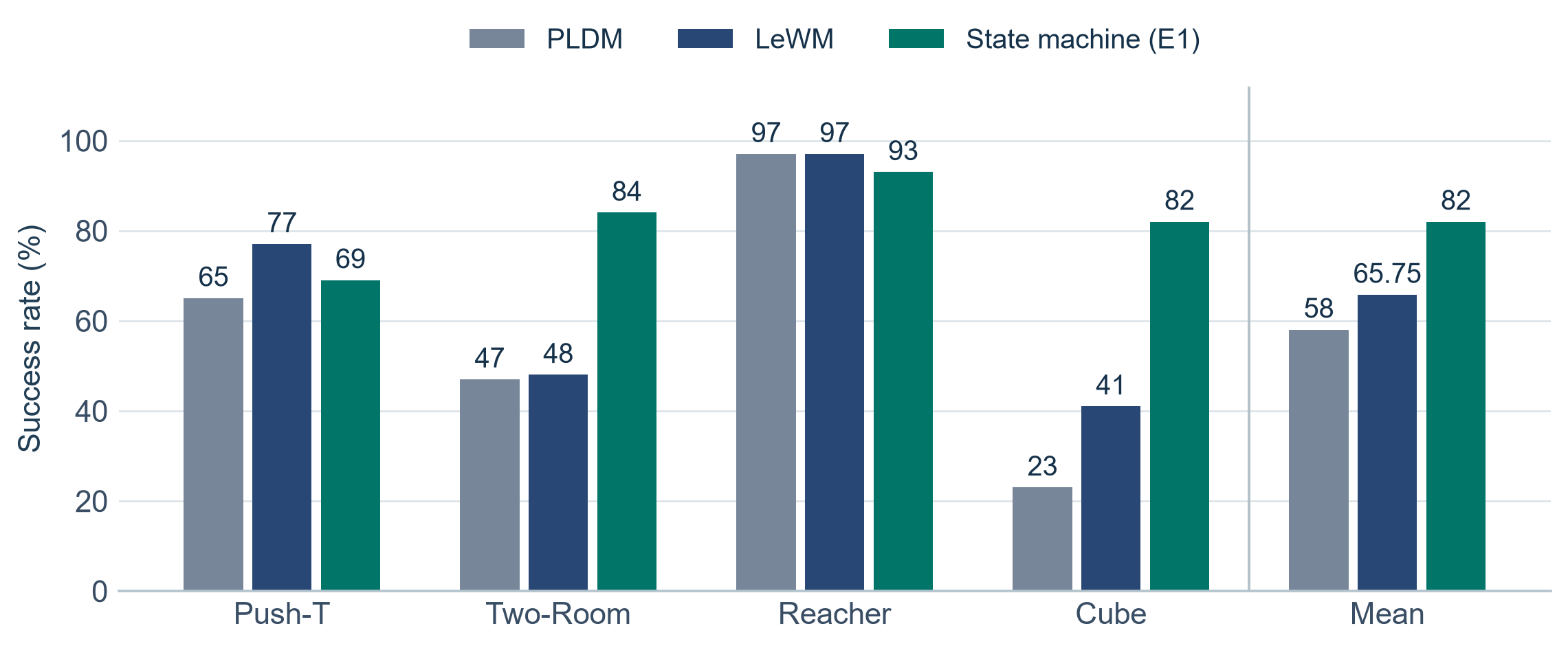}
\caption{Generalization success on 100 new tasks per environment. The final group shows the unweighted mean. The state machine uses its first-epoch checkpoint.}\label{fig:success}\end{figure}

After one epoch, the state machine achieves 82.00\% mean success on the four generalization sets, exceeding LeWM by 16.25 percentage points and PLDM by 24.00 points (Table~\ref{tab:1}, Figure~\ref{fig:success}). The mean reaches 82.50\% after two epochs.

The advantage is particularly pronounced on Two-Room and Cube. In just one epoch, success reaches 84\% and 82\%, respectively, exceeding LeWM by 36 and 41 percentage points. Appendix~\ref{app:cube} compares the robot's trajectories on the same Cube tasks.

Push-T results are sensitive to the evaluation device. On the same new tasks, E1 and LeWM achieve 69\% and 77\% on an RTX 4090 D. On an RTX 5060 Laptop GPU, the ordering reverses to 76\% and 71\%. We suspect that small differences in the distribution of candidate actions during CEM search contribute to this reversal (Appendix~\ref{app:devices}).

These results show that a small network can model dynamics and plan in complex visual control tasks by generating and reusing intermediate propositions.

\begin{table}[t]
\caption{Push-T with a shared representation. MSE is measured 15 and 30 physical steps ahead. FT denotes the fine-tuning epoch.}\label{tab:2}
\centering
\footnotesize\setlength{\tabcolsep}{2pt}
\begin{tabular*}{\linewidth}{@{\extracolsep{\fill}}lrrrr@{}}
\toprule
Model & Orig. & Gen. & MSE +15 & MSE +30 \\
\midrule
LeWM & \textbf{98\%} & 76\% & 0.03978 & 0.11071 \\
\midrule
SM FT1 & 95\% & 70\% & 0.03723 & 0.11170 \\
SM FT2 & 96\% & 80\% & 0.03542 & 0.09746 \\
SM FT3 & 97\% & \textbf{88\%} & 0.03303 & \textbf{0.07942} \\
SM FT4 & 96\% & 80\% & \textbf{0.02702} & 0.08513 \\
SM FT5 & 96\% & 86\% & 0.03094 & 0.07990 \\
\bottomrule
\end{tabular*}
\end{table}

We next examine the state machine as a predictor on Push-T under the parameter-matched, shared-representation setting of Section~\ref{sec:ft}. Table~\ref{tab:2} uses the LeWM score from this paired evaluation. With the visual encoder, action encoder, and projection heads fixed, the state machine reaches 88\% generalization success at the third fine-tuning epoch, 12 percentage points above LeWM. Its error 30 physical steps ahead falls by 28.3\%. Decoding the physical states also shows improvements in predicting future object position and rotation (Appendix~\ref{app:transfer}).

\subsection{Ablations and analysis of propositions}

\begin{table}[t]
\caption{Push-T component ablations. Long denotes the 36 generalization tasks that require at least 90 pixels of block displacement.}\label{tab:3}
\centering
\footnotesize\setlength{\tabcolsep}{2pt}
\begin{tabular*}{\linewidth}{@{\extracolsep{\fill}}llrrr@{}}
\toprule
ID & Variant & Orig. & Gen. & Long \\
\midrule
A0 & Full model & 84\% & \textbf{73\%} & \textbf{69.44\%} \\
\midrule
A1 & No recursion & 83\% & 55\% & 47.22\% \\
A2 & No memory & \textbf{87\%} & 64\% & 61.11\% \\
A3 & No compressor & 81\% & 67\% & 58.33\% \\
A4 & No comparator & 83\% & 69\% & 55.56\% \\
A5 & Static gates & 85\% & 72\% & 63.89\% \\
A6 & No pred. feedback & 82\% & 60\% & 50.00\% \\
A7 & No prop. feedback & 83\% & 66\% & 52.78\% \\
\bottomrule
\end{tabular*}
\end{table}

To measure the contribution of each component, we remove or change one mechanism at a time and train each variant from scratch on Push-T. Table~\ref{tab:3} compares all variants with the full model on the same device and under the same protocol. Appendix~\ref{app:devices} identifies the baseline for each experiment.

The full model achieves the highest success on both the new tasks and their long-range subset. All seven ablations reduce generalization performance on Push-T. Removing internal recursion costs 18 percentage points overall and 22.22 points on long-range tasks. Keeping all rounds but withholding the candidate prediction from the next round still costs 13 points overall.

\begin{figure*}[t]
\centering
\includegraphics[width=.91\linewidth]{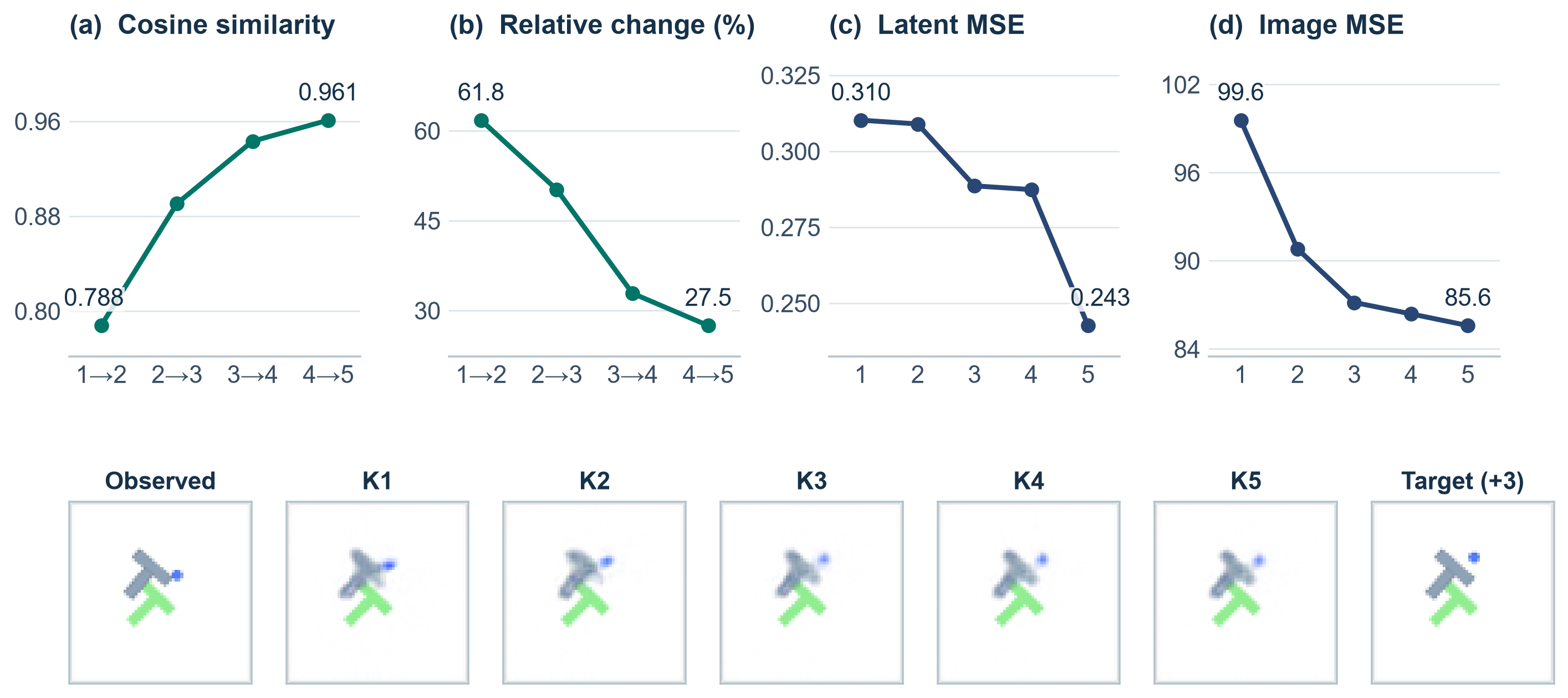}
\caption{Proposition evolution and visual decoding. Top, cosine similarity between successive propositions, relative change, world prediction error, and image reconstruction error. Bottom, the input for task 82, the five decoded propositions, and the actual observation three physical steps later.}
\label{fig:evolution}
\end{figure*}
To observe the propositions directly, we freeze the full model, record its propositions and candidate predictions, and train a separate decoder to recover future frames from proposition content. Mean cosine similarity between successive propositions rises from 0.788 to 0.961. Mean candidate prediction error drops by 21.8\%, and the final prediction improves on the first at 83\% of prediction positions. The decoder recovers visual information about the future from the generated content alone (Figure~\ref{fig:evolution}).

\begin{table}[t]
\caption{Push-T interventions. Replay uses the same actions in all three conditions.}\label{tab:4}
\centering
\footnotesize\setlength{\tabcolsep}{2pt}
\begin{tabular*}{\linewidth}{@{\extracolsep{\fill}}lrrr@{}}
\toprule
Condition & Gen. & Long & Replay MSE \\
\midrule
Full model & \textbf{69\%} & \textbf{63.89\%} & \textbf{0.6647} \\
\midrule
Fixed & 40\% & 25.00\% & 1.5310 \\
Shuffled & 9\% & 2.78\% & 2.3646 \\
\bottomrule
\end{tabular*}
\end{table}

\begin{figure}[t]\centering
\includegraphics[width=1\linewidth]{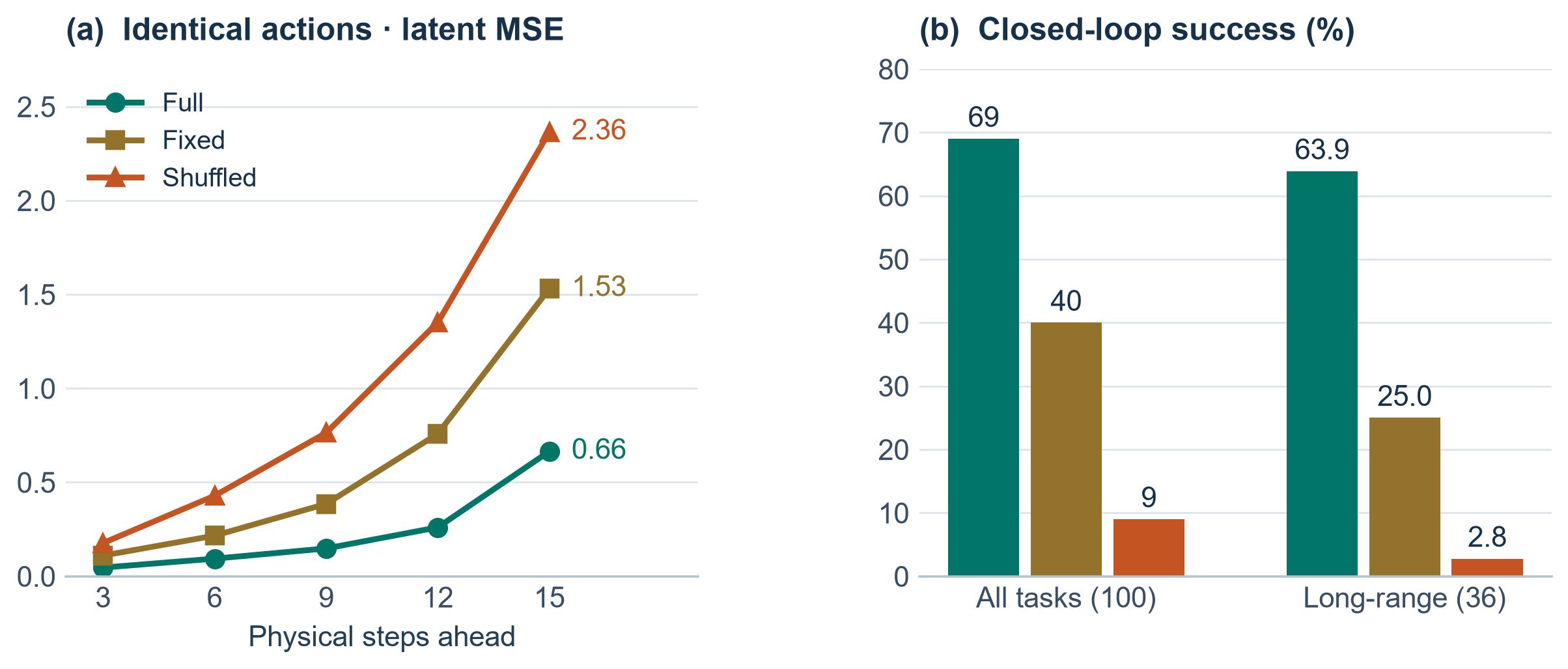}
\caption{Interventions on Push-T. Left, replay of the full model's actions. Right, replanning in each condition. Colors identify the full, fixed, and shuffled conditions.}\label{fig:interventions}\end{figure}
We then intervene on the propositions while holding the weights, parameter count, and number of rounds fixed. When all rounds use the first round's proposition content, success falls from 69\% to 40\%. Exchanging content between samples reduces success to 9\%. Even under replay of identical actions, shuffling raises MSE to 3.56 times that of the full model (Table~\ref{tab:4} and Figure~\ref{fig:interventions}). The propositions carry information specific to the current world and action, and subsequent computations use that information.

Finally, we ask whether value supervision affects how the machine assesses and updates propositions. With comparator supervision, the fraction of updates that improve the next prediction rises from 58.0\% to 67.5\%. The Spearman correlation between write strength and measured benefit rises from 0.001 to 0.157. Appendices~A--D report paired outcomes, physical probes, surprise measurements, and interventions.

\section{Limitations and Future Work}

Our experiments provide an initial test of the state machine in visual world modeling. Several questions remain open.

First, the diversity of the training data may strongly influence the discovery of useful intermediate propositions. When tasks and their solutions vary little, a network may learn a direct mapping and have little incentive to develop a more involved recursive procedure.

Second, we do not yet know the minimum model size at which networks develop the ability to generate propositions and reason recursively. Can a generator of limited capacity continue to improve as we allow more rounds? How does this ability depend on parameter count?

Third, the model uses a fixed internal depth. Problems may differ substantially in the amount of reasoning they require. A machine that decides for itself when to continue and when to commit an answer could adapt its computation to each problem.

We plan to investigate comparators learned through deep learning and reinforcement learning that can estimate the longer-term contributions of propositions. More diverse multimodal data would let us examine whether propositions learned in different modalities share representational structure and whether they transfer across tasks. This would bring us closer to the ideal generator considered in Section~3.

Finally, we plan to scale up the state machine and study how parameter count, data volume, proposition space capacity, and recursive depth interact.

\section{Conclusion}

We propose the state machine as a way to organize computation at a more fundamental level. We approximate this ideal machine with a neural network. By generating, evaluating, compressing, and reusing intermediate propositions, it builds new conditions from those already available and carries out longer derivations with the same parameters.

We demonstrate this approach in visual world models. Even with shared representations and the same parameter count, the state machine improves prediction and planning. Analysis and direct interventions show how the machine uses its own intermediate propositions.

We believe that the capacity of a neural network depends on more than how many parameters it has and how much knowledge it has learned. It also depends on whether it can discover new conditions, evaluate their worth, and turn completed computations into premises for further reasoning.

This perspective opens a way to study how neural networks can organize their own computation, accumulate intermediate results, and continue reasoning with knowledge they produce themselves.

\clearpage
\onecolumn
\appendix
\newcommand{\appsection}[1]{\clearpage\setcounter{figure}{0}\setcounter{table}{0}\section{#1}}
\renewcommand{\thetable}{\Alph{section}\arabic{table}}
\renewcommand{\thefigure}{\Alph{section}\arabic{figure}}
\renewcommand{\theHtable}{app.\Alph{section}.\arabic{table}}
\renewcommand{\theHfigure}{app.\Alph{section}.\arabic{figure}}
\appsection{Additional component ablations on Push-T}
\subsection{Task choice and results by planning round}

On Two-Room a direct prediction CNN trained for one epoch achieved 100\% success on the original tasks and 95\% on the generalization set (RTX PRO 6000, 100 tasks each). The ceiling on the original set was one reason we chose Push-T for the component ablations in the main text.

Table~\ref{tab:5} breaks down the generalization results in Table~\ref{tab:3} by round. We evaluated the same 100 tasks on an RTX 5090. Round 2 counts only tasks that first succeeded during the second round. The last column covers the 36 tasks requiring at least 90 pixels of T-block displacement.
\begin{table}[htbp]
\caption{Push-T generalization successes by planning round. Long-range tasks form a subset of the 100 tasks.}\label{tab:5}
\centering
\small\setlength{\tabcolsep}{3pt}
\begin{tabular*}{\linewidth}{@{\extracolsep{\fill}}lrrrr@{}}
\toprule
ID & First round & Added in round 2 & Total & Long range \\
\midrule
A0 & 48 & 25 & 73/100 & 25/36 \\
A1 & 26 & 29 & 55/100 & 17/36 \\
A2 & 45 & 19 & 64/100 & 22/36 \\
A3 & 52 & 15 & 67/100 & 21/36 \\
A4 & 43 & 26 & 69/100 & 20/36 \\
A5 & 51 & 21 & 72/100 & 23/36 \\
A6 & 31 & 29 & 60/100 & 18/36 \\
A7 & 43 & 23 & 66/100 & 19/36 \\
\bottomrule
\end{tabular*}
\end{table}

Without internal recursion, first-round successes fell from 48 to 26. Four additional second-round recoveries left a net deficit of 18. Without learned compression, first-round successes rose to 52, but the second round added only 15 for a total of 67.

\subsection{Paired outcomes}
\begin{figure}[htbp]\centering
\includegraphics[width=.90\linewidth]{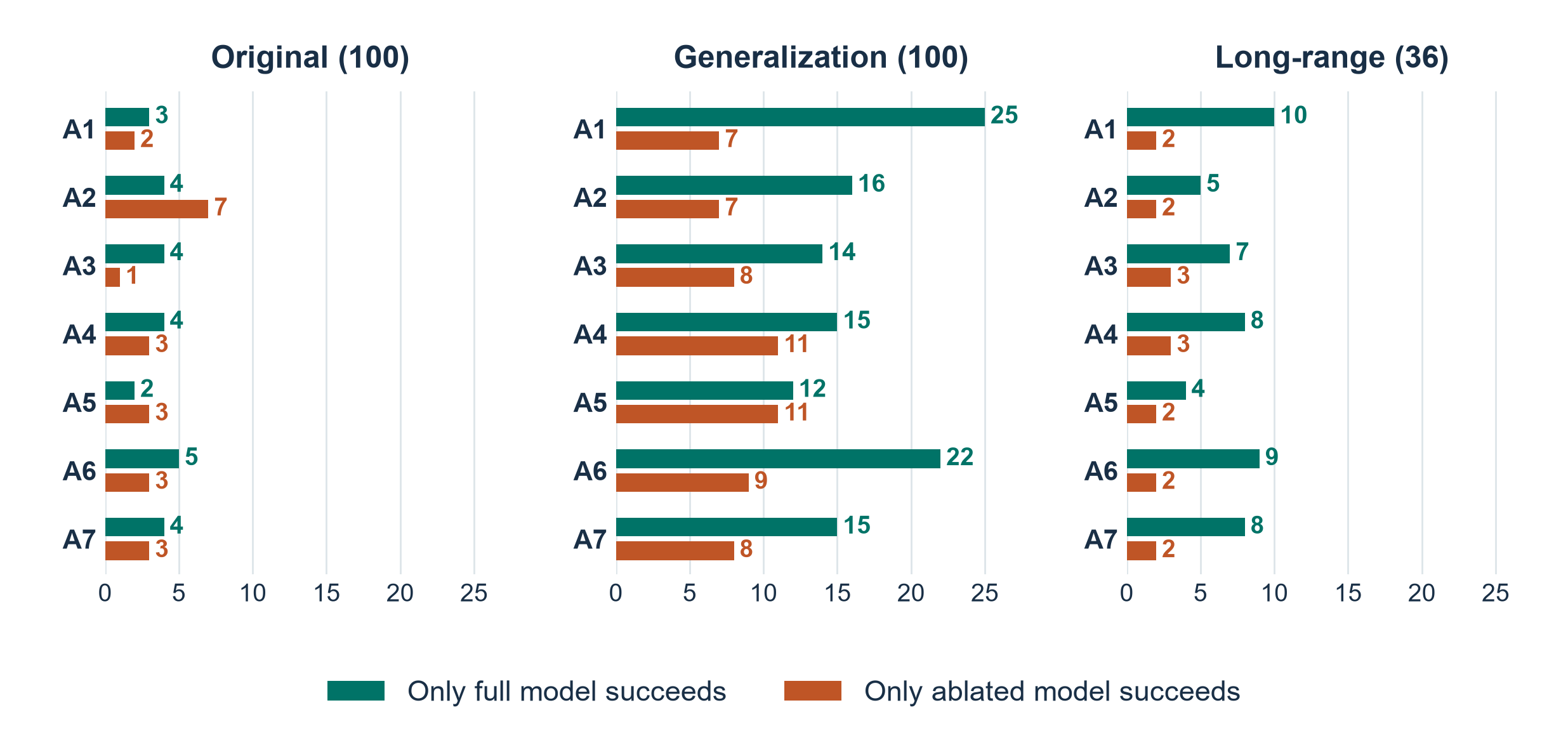}
\caption{Task-by-task comparison of the full model with each ablation. Green counts successes unique to the full model and orange counts successes unique to the ablation. The plots omit tasks with identical outcomes.}\label{fig:pairs}\end{figure}
Static gates (A5) change the aggregate success rate by just one percentage point. Yet outcomes differ on 23 tasks. The full model alone succeeds on 12 and A5 alone on 11.

\appsection{Physical information in latent representations}
\subsection{Probing physical quantities on Push-T}

We freeze the independently trained state machine E1 and the official LeWM. We fit separate readouts on 11,264 simulator images, split into 8,192 training, 1,024 validation, and 2,048 test images. For each property we fit ridge regression and a multilayer perceptron with a single hidden layer of 128 units \citep{r38,r39}. We standardize inputs and targets using statistics from the probe training set. We represent position by two coordinates and orientation by its sine and cosine. The tables report MSE on standardized targets and the mean Pearson correlation $r$ across output components. Physical state is available only for probe training and evaluation.
\begin{table}[htbp]
\caption{Linear probes of physical quantities on Push-T. Lower MSE and higher Pearson $r$ indicate better readout.}\label{tab:6}
\centering
\small\setlength{\tabcolsep}{3pt}
\begin{tabular*}{\linewidth}{@{\extracolsep{\fill}}lrrrr@{}}
\toprule
Property & Ours MSE & LeWM MSE & Ours $r$ & LeWM $r$ \\
\midrule
Pusher position & 0.0293 & 0.0755 & 0.985 & 0.961 \\
T-block position & 0.0692 & 0.0151 & 0.965 & 0.992 \\
T-block angle & 0.5476 & 0.0897 & 0.676 & 0.954 \\
\bottomrule
\end{tabular*}
\end{table}

\begin{table}[htbp]
\caption{Nonlinear probes of physical quantities on Push-T.}\label{tab:7}
\centering
\small\setlength{\tabcolsep}{3pt}
\begin{tabular*}{\linewidth}{@{\extracolsep{\fill}}lrrrr@{}}
\toprule
Property & Ours MSE & LeWM MSE & Ours $r$ & LeWM $r$ \\
\midrule
Pusher position & 0.0150 & 0.0302 & 0.993 & 0.985 \\
T-block position & 0.0229 & 0.0051 & 0.989 & 0.997 \\
T-block angle & 0.1558 & 0.0324 & 0.919 & 0.984 \\
\bottomrule
\end{tabular*}
\end{table}

We also transform the nonlinear probe outputs back to simulator units. We report mean Euclidean position error and the shortest circular angular distance,
\[
 E_{\rm pos}=\frac1N\sum_i\|\hat p_i-p_i\|_2,\qquad
 E_{\rm angle}=\frac1N\sum_i|\operatorname{atan2}(\sin\Delta\theta_i,\cos\Delta\theta_i)|,
 \qquad \Delta\theta_i=\hat\theta_i-\theta_i .
\]
Angles are converted to degrees. Positions use the $512\times512$ simulator coordinate system.
\begin{table}[htbp]
\caption{Mean physical errors of the nonlinear probes.}\label{tab:8}
\centering
\small\setlength{\tabcolsep}{3pt}
\begin{tabular*}{\linewidth}{@{\extracolsep{\fill}}lrr@{}}
\toprule
Property & State machine & LeWM \\
\midrule
Pusher position & 15.06 px & 20.69 px \\
T-block position & 16.19 px & 7.45 px \\
T-block angle & 14.36$^\circ$ & 5.85$^\circ$ \\
\bottomrule
\end{tabular*}
\end{table}

Both representations encode position and orientation. The state machine has 5.63 pixels less error on pusher position. LeWM has 8.74 pixels less error on T-block position and $8.51^\circ$ less error on orientation. Appendix~\ref{app:transfer} measures prediction of future physical states using a shared visual representation.

\clearpage
\subsection{Position information in Two-Room propositions}

We freeze the 1,802,772-parameter E1 model and the official LeWM. We fit linear probes using 8,192 training, 1,024 validation, and 2,048 test trajectories. The current position is at physical step 15 and the future position at step 20. Errors are in pixels at $224\times224$ resolution. We probe the visual encoder outputs, the generated content $F$, and the candidate change $\Delta W$ that feeds back during recursion.
\begin{table}[htbp]
\caption{Two-Room position error at the current time (pixels).}\label{tab:9}
\centering
\small\setlength{\tabcolsep}{3pt}
\begin{tabular*}{\linewidth}{@{\extracolsep{\fill}}lrrr@{}}
\toprule
Probe input & Mean & Median & P95 \\
\midrule
LeWM world state & 4.13 & 3.52 & 9.23 \\
State machine world state & 0.18 & 0.13 & 0.48 \\
Random visual encoder & 0.63 & 0.35 & 2.07 \\
Proposition content $F$ & 0.74 & 0.52 & 2.06 \\
Prediction feedback $\Delta W$ & 2.09 & 1.63 & 5.52 \\
\bottomrule
\end{tabular*}
\end{table}

The mean error when reading the current position from proposition content alone is 0.74 pixels.

We next ask whether a proposition contains information about the future position conditional on the action. To isolate the contribution of the generation process from the presence of the action, we include a direct concatenation of state and action as a control.
\begin{table}[htbp]
\caption{Two-Room position error five physical steps ahead (pixels).}\label{tab:10}
\centering
\small\setlength{\tabcolsep}{3pt}
\begin{tabular*}{\linewidth}{@{\extracolsep{\fill}}lrrr@{}}
\toprule
Probe input & Mean & Median & P95 \\
\midrule
LeWM current state & 14.48 & 13.32 & 30.00 \\
State machine current state & 13.71 & 12.84 & 28.82 \\
State and action $[W,U]$ & 2.11 & 1.10 & 7.77 \\
Proposition content $F$ & 1.25 & 0.90 & 3.54 \\
Prediction feedback $\Delta W$ & 1.50 & 1.14 & 3.92 \\
\bottomrule
\end{tabular*}
\end{table}

Reading future position from the generated content reduces the mean error by 40.8\% relative to direct concatenation. Shuffling the correspondence between propositions and targets raises the error to 54.76 pixels. The generator reorganizes available conditions into a form that is easier for a subsequent computation to read.

\appsection{Violation of expectation on Push-T}
Following the expectation-violation experiments in LeWM and related work on intuitive physics \citep{r13,r41,r42}, we perturb spatial position or visual appearance. For 256 independently generated trajectories, we construct three outcomes after applying the action at physical step 50 and before rendering that frame.

\textbf{Normal motion.} We leave the simulator state unchanged.

\textbf{Teleportation.} We move both the pusher and the T-block.

\textbf{Recoloring.} We leave the physical state unchanged and turn the T-block red.

The three conditions share the same history, actions, and prediction made 15 physical steps before the event. The predictor has no access to the event outcome. For an event $e$, we define surprise as
\[
 S_e=\mse\big(\hat W_{t+H},E(X^e_{t+H})\big).
\]
\begin{figure}[htbp]\centering
\includegraphics[width=.89\linewidth]{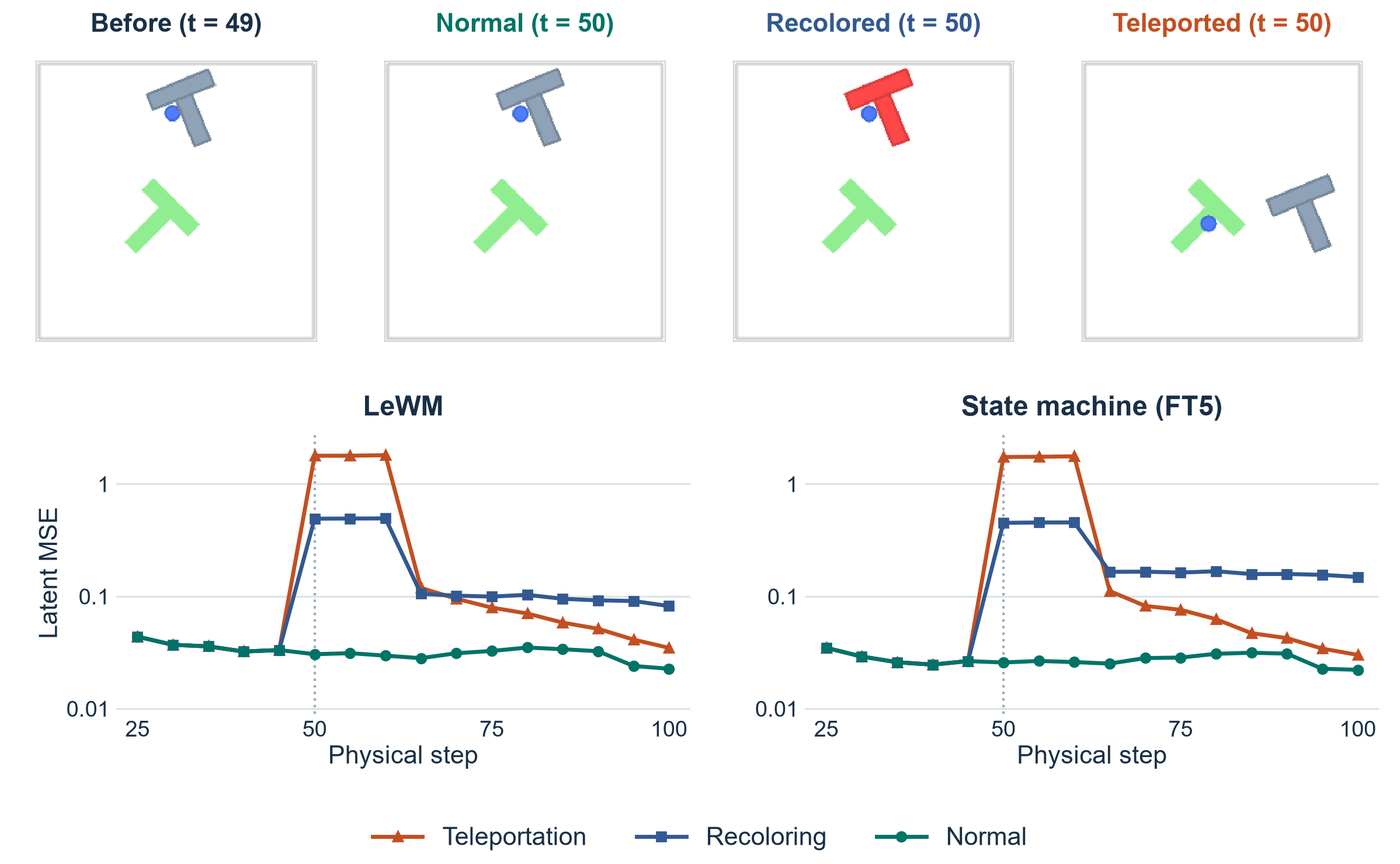}
\caption{Push-T violations of expectation. Top, one trajectory immediately before the event and the three outcomes. Bottom, mean latent MSE for LeWM and FT5 on 256 trajectories at a horizon of 15 physical steps. The horizontal axis gives the target physical step. The vertical axis is logarithmic.}\label{fig:surprise}\end{figure}

At step 50, the mean prediction error for both LeWM and FT5 is highest under teleportation, followed by recoloring. Both perturbations change the image and affect the surprise score. The score can respond to appearance as well as to changes in physical state. We therefore also evaluate future motion against simulator states in Appendix~\ref{app:transfer}.

\appsection{Proposition evolution, use, and value}
\subsection{Evolution during recursion}

We freeze the full Push-T model and replay the actions it executed in its first planning round on each of the 100 generalization tasks. Five prediction positions per task and five rounds per position yield 500 sequences and 2,500 candidate predictions. We flatten the spatial and channel dimensions of $F^k$ to calculate cosine similarity and relative change between successive propositions,
\[
 S_k=\frac{\langle F^k,F^{k+1}\rangle}{\|F^k\|_2\|F^{k+1}\|_2+\epsilon},
 \qquad R_k=\frac{\|F^{k+1}-F^k\|_2}{\|F^k\|_2+\epsilon}.
\]
Candidate error is the MSE between the candidate world at that round and the encoding of the actual future frame.
\begin{table}[htbp]
\caption{Evolution of propositions and candidate predictions across internal rounds.}\label{tab:11}
\centering
\small\setlength{\tabcolsep}{3pt}
\begin{tabular*}{\linewidth}{@{\extracolsep{\fill}}lrrrr@{}}
\toprule
Round & Adjacent cosine & Relative change & World MSE & Image MSE \\
\midrule
1 & --- & --- & 0.3102 & 99.57 \\
2 & 0.788 & 61.8\% & 0.3090 & 90.81 \\
3 & 0.891 & 50.2\% & 0.2886 & 87.17 \\
4 & 0.943 & 32.9\% & 0.2874 & 86.39 \\
5 & 0.961 & 27.5\% & 0.2427 & 85.59 \\
\bottomrule
\end{tabular*}
\end{table}

Successive propositions become more similar and mean world prediction error falls by 21.8\%. In 415 of 500 sequences the final prediction improves on the first. The last round achieves the lowest error in 349 sequences. Only 47 improve strictly at every round. The smallest change in proposition content occurs between rounds four and five, yet it yields the largest drop in mean prediction error. A small adjustment can have a large effect on the outcome.

\subsection{Recovering future frames from proposition content}
We train a convolutional decoder on 4,096 independently generated trajectories for 22 epochs. The same decoder serves every round. At training time we sample a round at random for each target time. The decoder receives only $F$ and predicts the residual from the training-set mean background,
\[
 \hat X_{t+h}^{\,k}=D_\psi(F_h^k)+\bar X_{\rm train}.
\]
It has no direct access to the current frame, action encoding, or world representation. Reconstructions are $64\times64$ while the world model still receives $224\times224$ RGB images.

On a 0--255 pixel scale, mean image MSE falls from 99.57 to 85.59, a reduction of 14.0\%. Keeping the prediction position and round fixed but shifting decoded images by 50 tasks in cyclic order raises final-round MSE to 390.32, or 4.56 times the matched error. Proposition content thus retains visual information about the future of the particular sample. Task 82 in Figure~\ref{fig:evolution} ranks 50th out of 100 by final-round decoding error at the first world step.
\begin{figure}[htbp]\centering
\includegraphics[width=.81\linewidth]{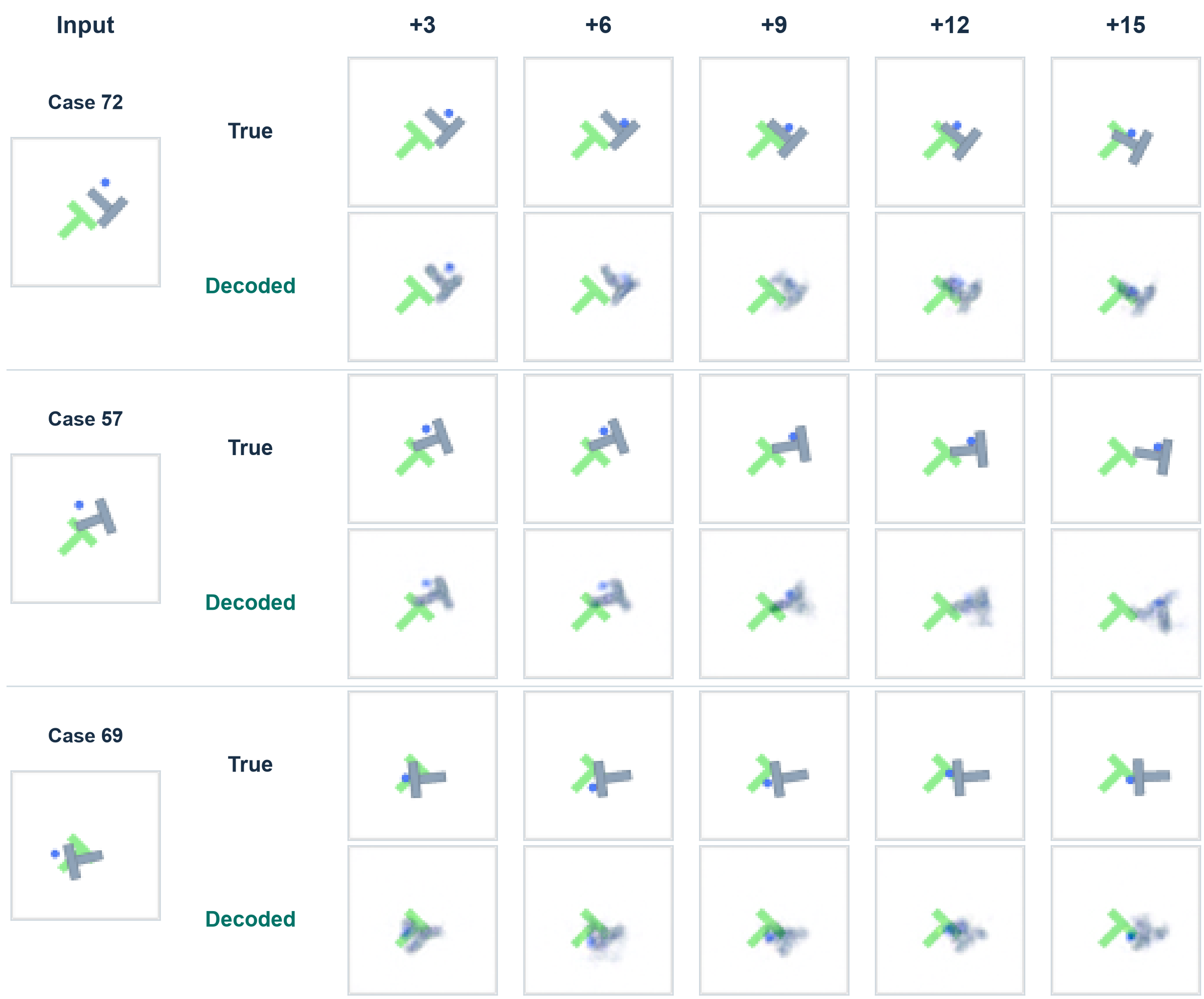}
\caption{Decoding the future from proposition content. The left column shows the input. For each example, the upper row shows observations and the lower row shows frames decoded from round five. Columns give physical steps ahead. We show ranks 25, 50, and 75 by mean decoding error across the five horizons.}\label{fig:decoding}\end{figure}

\subsection{Recursion depth and the error distribution}
To ask whether recursion amplifies error for a small number of samples, we separate the distribution by round and physical horizon. Each world step inherits the committed prediction and memory of the preceding step. Comparing rounds within a step measures how the candidate changes for that same target.
\begin{table}[htbp]
\caption{Distribution of candidate prediction errors, pooled across horizons.}\label{tab:12}
\centering
\small\setlength{\tabcolsep}{3pt}
\begin{tabular*}{\linewidth}{@{\extracolsep{\fill}}lrrrrr@{}}
\toprule
Round & Mean & Median & P90 & P95 & P99 \\
\midrule
1 & 0.3102 & 0.1532 & 0.4389 & 0.5633 & 1.4022 \\
2 & 0.3090 & 0.1548 & 0.4469 & 0.6493 & 1.5916 \\
3 & 0.2886 & 0.1468 & 0.4102 & 0.5590 & 1.4780 \\
4 & 0.2874 & 0.1466 & 0.3970 & 0.5401 & 1.5811 \\
5 & 0.2427 & 0.1025 & 0.3297 & 0.4573 & 1.4584 \\
\bottomrule
\end{tabular*}
\end{table}

\begin{table}[htbp]
\caption{Distribution of final-round errors by physical prediction horizon.}\label{tab:13}
\centering
\small\setlength{\tabcolsep}{3pt}
\begin{tabular*}{\linewidth}{@{\extracolsep{\fill}}lrrrrr@{}}
\toprule
Physical steps & Mean & Median & P90 & P95 & P99 \\
\midrule
+3 & 0.0463 & 0.0237 & 0.0996 & 0.1360 & 0.2439 \\
+6 & 0.0937 & 0.0713 & 0.1852 & 0.2760 & 0.3940 \\
+9 & 0.1482 & 0.1206 & 0.2827 & 0.3302 & 0.4450 \\
+12 & 0.2603 & 0.1756 & 0.3804 & 0.6031 & 2.1352 \\
+15 & 0.6647 & 0.1802 & 0.7115 & 1.1417 & 5.6821 \\
\bottomrule
\end{tabular*}
\end{table}

Mean, median, P90, and P95 are all lower in round five than in round one. P99 fluctuates without increasing consistently. The tail changes more with the external horizon. From 12 to 15 physical steps ahead, the median rises from 0.1756 to 0.1802 while the mean rises from 0.2603 to 0.6647.
\begin{table}[htbp]
\caption{Refinement at each horizon. The last column gives the fraction for which round 5 improves on round 1.}\label{tab:14}
\centering
\small\setlength{\tabcolsep}{3pt}
\begin{tabular*}{\linewidth}{@{\extracolsep{\fill}}lrrr@{}}
\toprule
Physical steps & Round 1 MSE & Round 5 MSE & Improved \\
\midrule
+3 & 0.1101 & 0.0463 & 94\% \\
+6 & 0.1573 & 0.0937 & 88\% \\
+9 & 0.1913 & 0.1482 & 82\% \\
+12 & 0.3374 & 0.2603 & 83\% \\
+15 & 0.7551 & 0.6647 & 68\% \\
Mean & 0.3102 & 0.2427 & 83\% \\
\bottomrule
\end{tabular*}
\end{table}

\begin{figure}[htbp]\centering
\includegraphics[width=.84\linewidth]{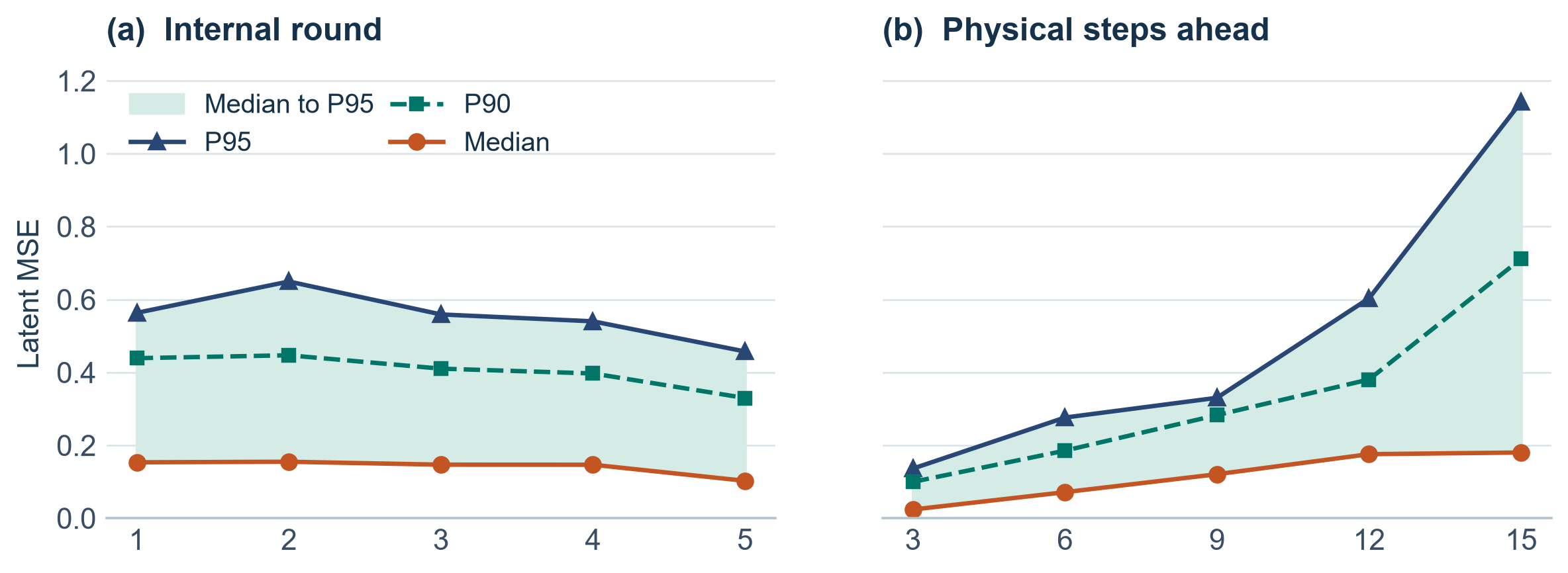}
\caption{Error distributions by internal round, pooled over five positions (left), and by horizon at round five (right). The band spans the median to the 95th percentile.}\label{fig:tails}\end{figure}
Mean prediction error improves at all five horizons.

\clearpage
\subsection{Fixing and shuffling propositions on Push-T}
We intervene on the content generated by the Writer. For general methodology on interventions in intermediate activations, see \citet{r40}.

\textbf{Fixed.} At each world step, we store the first round's $F^1$. All subsequent rounds still run the Writer, but the world generator always receives that step's $F^1$. At the next world step we obtain a new first-round proposition.

\textbf{Shuffled.} We pair tasks and exchange the proposition content of candidates with the same index at every world step and internal round. The exchanged content enters the next round's feedback and the end-of-step memory update.

The three conditions use identical weights, parameter counts, internal depths, and planning budgets. Each candidate comprises five world steps with five rounds each.
\begin{table}[htbp]
\caption{Closed-loop Push-T performance under proposition interventions. Round counts are out of 100.}\label{tab:15}
\centering
\small\setlength{\tabcolsep}{3pt}
\begin{tabular*}{\linewidth}{@{\extracolsep{\fill}}lrrrr@{}}
\toprule
Condition & First round & Added in round 2 & Success & Long range \\
\midrule
Full model & 46 & 23 & 69\% & 63.89\% \\
Fixed & 36 & 4 & 40\% & 25.00\% \\
Shuffled & 7 & 2 & 9\% & 2.78\% \\
\bottomrule
\end{tabular*}
\end{table}

Fixing the content costs 29 percentage points of success. Shuffling costs 60 points.

To remove the effect of replanning, we replay the full model's first 15 executed actions on each generalization task. All branches share the same initial observations, action sequence, and actual future. The shuffled branch retains the same sample pairing as in closed-loop evaluation.
\begin{table}[htbp]
\caption{Prediction MSE under replay of the full model's actions.}\label{tab:16}
\centering
\small\setlength{\tabcolsep}{3pt}
\begin{tabular*}{\linewidth}{@{\extracolsep{\fill}}lrrr@{}}
\toprule
Physical steps & Full model & Fixed & Shuffled \\
\midrule
+3 & 0.0463 & 0.1101 & 0.1768 \\
+6 & 0.0937 & 0.2163 & 0.4287 \\
+9 & 0.1482 & 0.3853 & 0.7637 \\
+12 & 0.2603 & 0.7582 & 1.3512 \\
+15 & 0.6647 & 1.5310 & 2.3646 \\
\bottomrule
\end{tabular*}
\end{table}

Both interventions increase the error at the first world step. By step 15, error reaches 2.30 times the full model's error under fixing and 3.56 times under shuffling.

\subsection{Downstream value of a write}

On each Push-T task, we study the first four write positions that can influence the next prediction, giving 400 paired samples. For a proposition $P=[W,U,F]$, where $W$ is the world representation, $U$ the action encoding, and $F$ the generated content, the regular update to group $g$ is
\[
 M'^g=\alpha^g M^g+(1-\alpha^g)C(M)^g+\beta^gP .
\]
We hold the predicted world and next action fixed. We compare the full update with keeping the old memory, removing the write while retaining compression, and removing only $F$ from the write term.
\begin{table}[htbp]
\caption{Effect of writing a proposition on the next prediction, over 400 paired comparisons.}\label{tab:17}
\centering
\small\setlength{\tabcolsep}{3pt}
\begin{tabular*}{\linewidth}{@{\extracolsep{\fill}}lrr@{}}
\toprule
Update & Next-step MSE & Full update wins \\
\midrule
Full update & 0.2915 & --- \\
Keep previous memory & 0.3179 & 67.50\% \\
Compress with $\beta=0$ & 0.3173 & 65.75\% \\
Zero only $F$ in the write term & 0.3022 & 67.75\% \\
\bottomrule
\end{tabular*}
\end{table}

The full update reduces error in 270 of 400 comparisons with keeping the old memory. Removing only the generated content, while retaining the world, action, and gate values, raises mean error from 0.2915 to 0.3022. This directly measures the value of using generated content as a premise for the next computation.

\clearpage
\subsection{Learned gates and proposition value supervision}

We hold the current proposition, old memory, and compressed representation fixed, changing only the six gates for this update. Fixed gates use averages over the first 512 training windows in training order. Uniform random gates are independent draws from $[0,1]$. Shuffled gates exchange entire maps across tasks at the same prediction position, preserving the distribution of values and spatial structure. For both randomized conditions we repeat the intervention 32 times and average errors at each position before comparison.
\begin{table}[htbp]
\caption{Next-step prediction with alternative gates. The last column reports paired wins for the learned gates.}\label{tab:18}
\centering
\small\setlength{\tabcolsep}{3pt}
\begin{tabular*}{\linewidth}{@{\extracolsep{\fill}}lrr@{}}
\toprule
Gates & Next-step MSE & Learned gates win \\
\midrule
Learned & 0.2915 & --- \\
Training-set means & 0.3052 & 73.25\% \\
Uniform random & 0.3009 & 72.75\% \\
Shuffled across tasks & 0.2972 & 68.50\% \\
\bottomrule
\end{tabular*}
\end{table}

Can a gate assigned before writing indicate how much the write will help? To reduce the influence of the learned gate magnitude on the measured benefit, we fix all six gates at their training means and turn off one group's write gate at a time. The benefit of writing to group $g$ at the reference strength is
\[
 V_g=\mathcal L_{\beta_g=0}-\mathcal L_{\rm fixed}.
\]
We rank samples using the spatial mean of the model's write gate before intervention,
$\bar\beta_g=N^{-1}\sum_{i=1}^N\beta_{i,g}$,
and compute its Spearman correlation with $V_g$. We calculate this correlation separately for three memory groups and four prediction positions and average the 12 results equally.
\begin{table}[htbp]
\caption{Value supervision and the relation between write strength and measured benefit.}\label{tab:19}
\centering
\small\setlength{\tabcolsep}{3pt}
\begin{tabular*}{\linewidth}{@{\extracolsep{\fill}}lrr@{}}
\toprule
Model & Updates that improve prediction & Spearman \\
\midrule
Full model & 67.5\% & 0.157 \\
A4, no comparator supervision & 58.0\% & 0.001 \\
\bottomrule
\end{tabular*}
\end{table}

With comparator supervision, the fraction of writes that improve prediction increases by 9.5 percentage points. Mean Spearman correlation rises from 0.001 to 0.157.
\begin{figure}[htbp]\centering
\includegraphics[width=.75\linewidth]{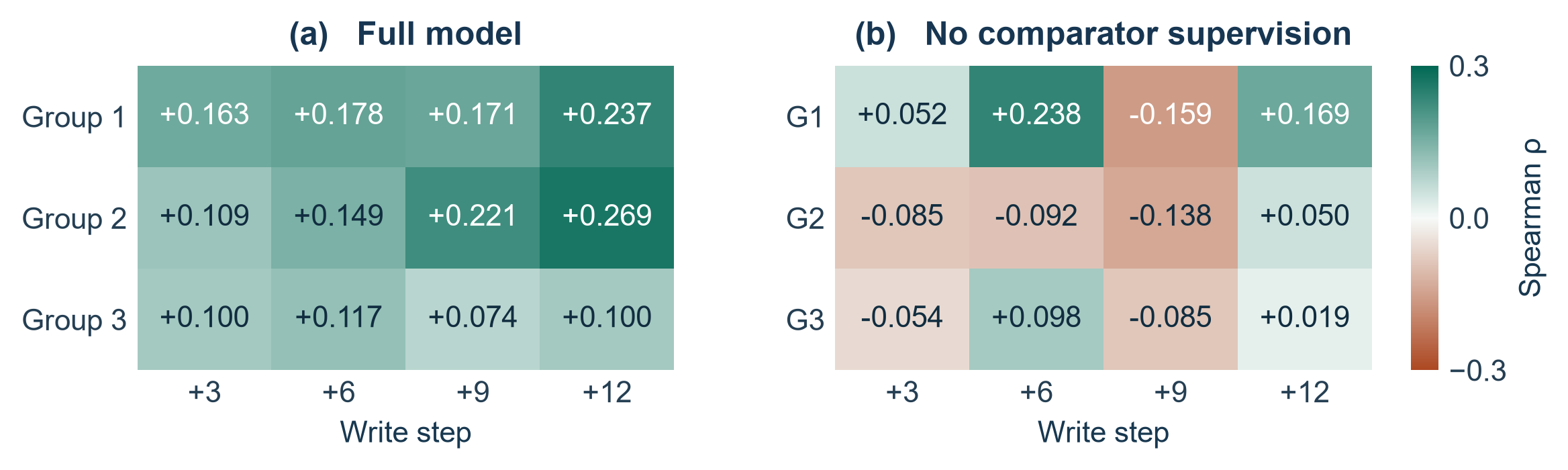}
\caption{Spearman correlation between the write gate and benefit at reference strength. Each cell uses the same 100 tasks. Rows index memory groups and columns index write times. Benefit is measured three physical steps later.}\label{fig:gates}\end{figure}

By comparing downstream predictions, the machine learns an update signal associated with the actual contribution of a proposition without direct labels for its content. Tables~\ref{tab:17}--\ref{tab:19} use FP32 on an RTX 5060 Laptop GPU, with each model's own world representations and training-set gate statistics. Tables~\ref{tab:15} and~\ref{tab:16} use the original mixed-precision intervention records.

\appsection{World dynamics with shared representations}\label{app:transfer}
\subsection{Closed-loop performance during fine-tuning}
We freeze LeWM's encoders and projection heads and fit the state machine predictor in the same space. We save five successive epochs as FT1 through FT5 and use LeWM's public weights directly. All checkpoints have the same planning budget and success criteria on 100 original and 100 new Push-T tasks.
\begin{table}[htbp]
\caption{Closed-loop Push-T performance with shared representations. The last three columns use the generalization set.}\label{tab:20}
\centering
\small\setlength{\tabcolsep}{3pt}
\begin{tabular*}{\linewidth}{@{\extracolsep{\fill}}lrrrr@{}}
\toprule
Model & Original & First round & Added in round 2 & Final \\
\midrule
LeWM & 98\% & 52\% & 24 & 76\% \\
SM FT1 & 95\% & 42\% & 28 & 70\% \\
SM FT2 & 96\% & 52\% & 28 & 80\% \\
SM FT3 & 97\% & 60\% & 28 & 88\% \\
SM FT4 & 96\% & 60\% & 20 & 80\% \\
SM FT5 & 96\% & 65\% & 21 & 86\% \\
\bottomrule
\end{tabular*}
\end{table}

FT3 achieves the highest generalization success, 12 percentage points above the paired LeWM baseline. FT5 solves 65 tasks in the first round, 13 more than LeWM.

\subsection{Open-loop prediction}
We sample one starting point from each of 256 validation trajectories. Every model receives the same three past frames and corresponding actions, then predicts six world steps autoregressively from recorded actions. Each step covers five physical steps. No future observation is fed back. Sharing the embedding space lets us compare MSE directly.
\begin{table}[htbp]
\caption{Open-loop MSE in the common latent space. Horizons are in physical steps.}\label{tab:21}
\centering
\small\setlength{\tabcolsep}{3pt}
\begin{tabular*}{\linewidth}{@{\extracolsep{\fill}}lrrrrrr@{}}
\toprule
Model & +5 & +10 & +15 & +20 & +25 & +30 \\
\midrule
LeWM & 0.00830 & 0.02269 & 0.03978 & 0.05945 & 0.08484 & 0.11071 \\
SM FT1 & 0.00832 & 0.02030 & 0.03723 & 0.05907 & 0.08233 & 0.11170 \\
SM FT2 & 0.00646 & 0.01999 & 0.03542 & 0.05303 & 0.07425 & 0.09746 \\
SM FT3 & 0.00602 & 0.01863 & 0.03303 & 0.04599 & 0.06083 & \textbf{0.07942} \\
SM FT4 & 0.00540 & \textbf{0.01455} & \textbf{0.02702} & \textbf{0.04271} & 0.06380 & 0.08513 \\
SM FT5 & \textbf{0.00520} & 0.01645 & 0.03094 & 0.04612 & \textbf{0.05936} & 0.07990 \\
\bottomrule
\end{tabular*}
\end{table}

At physical step 15, FT4 reduces MSE from 0.03978 to 0.02702 (32.1\%). At step 30, FT3 reduces it from 0.11071 to 0.07942 (28.3\%). From FT2 onward the mean error at each of the six horizons is lower than the corresponding LeWM error.
\begin{figure}[htbp]\centering
\includegraphics[width=.69\linewidth]{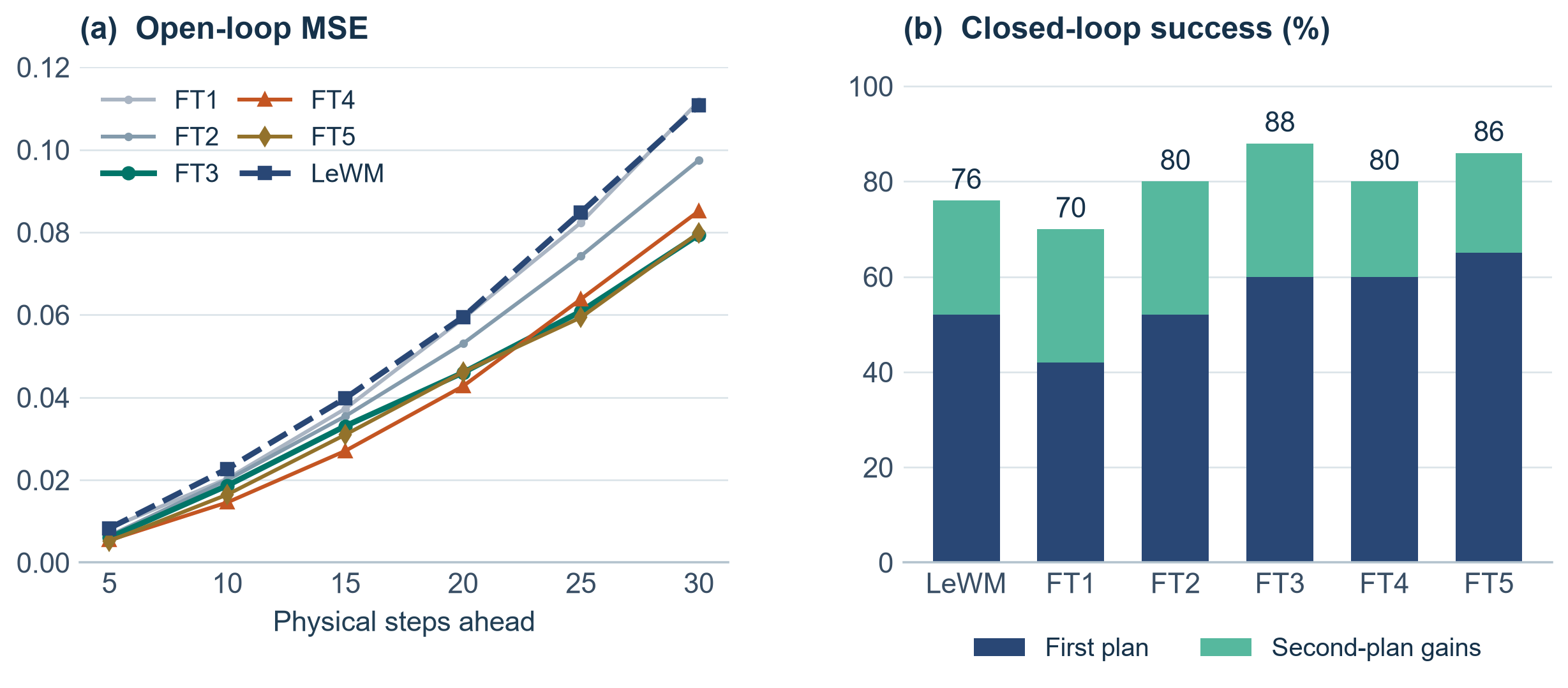}
\caption{Open-loop prediction and closed-loop planning with shared representations. Left, latent MSE by physical horizon. Right, successes in the first round and additional successes in the second.}\label{fig:transfer}\end{figure}

\subsection{Decoding future physical states}
On an RTX 5060 Laptop GPU, we freeze LeWM and FT3, FT4, and FT5. A single readout serves all four. It has two hidden layers of width 256 and GELU activations \citep{r50}. We fit it on 4,096 frames and select the training epoch using 1,024 other frames. We split training, validation, and test data by trajectory.

The readout $D_\psi$ maps the predicted world representation to physical state, $\hat S_{t+h}=D_\psi(\hat W_{t+h})$. The model rolls out $\hat W_{t+h}$ from observation history and actions. Physical states are used only to fit the readout and evaluate predictions.
\begin{table}[htbp]
\caption{Mean physical prediction errors 15 steps ahead.}\label{tab:22}
\centering
\small\setlength{\tabcolsep}{3pt}
\begin{tabular*}{\linewidth}{@{\extracolsep{\fill}}lrrr@{}}
\toprule
Model & Pusher (px) & T-block (px) & Angle (deg) \\
\midrule
LeWM & 9.10 & 7.63 & 3.348 \\
SM FT3 & 8.83 & 6.09 & \textbf{2.995} \\
SM FT4 & 8.59 & \textbf{5.95} & \textbf{2.995} \\
SM FT5 & \textbf{8.36} & 5.98 & 3.096 \\
\bottomrule
\end{tabular*}
\end{table}

\begin{table}[htbp]
\caption{Mean physical prediction errors 30 steps ahead.}\label{tab:23}
\centering
\small\setlength{\tabcolsep}{3pt}
\begin{tabular*}{\linewidth}{@{\extracolsep{\fill}}lrrr@{}}
\toprule
Model & Pusher (px) & T-block (px) & Angle (deg) \\
\midrule
LeWM & 11.34 & 11.01 & 5.381 \\
SM FT3 & 11.18 & \textbf{9.03} & 4.995 \\
SM FT4 & \textbf{10.84} & 9.32 & 5.247 \\
SM FT5 & 11.12 & 9.08 & \textbf{4.865} \\
\bottomrule
\end{tabular*}
\end{table}

\begin{figure}[htbp]\centering
\includegraphics[width=.93\linewidth]{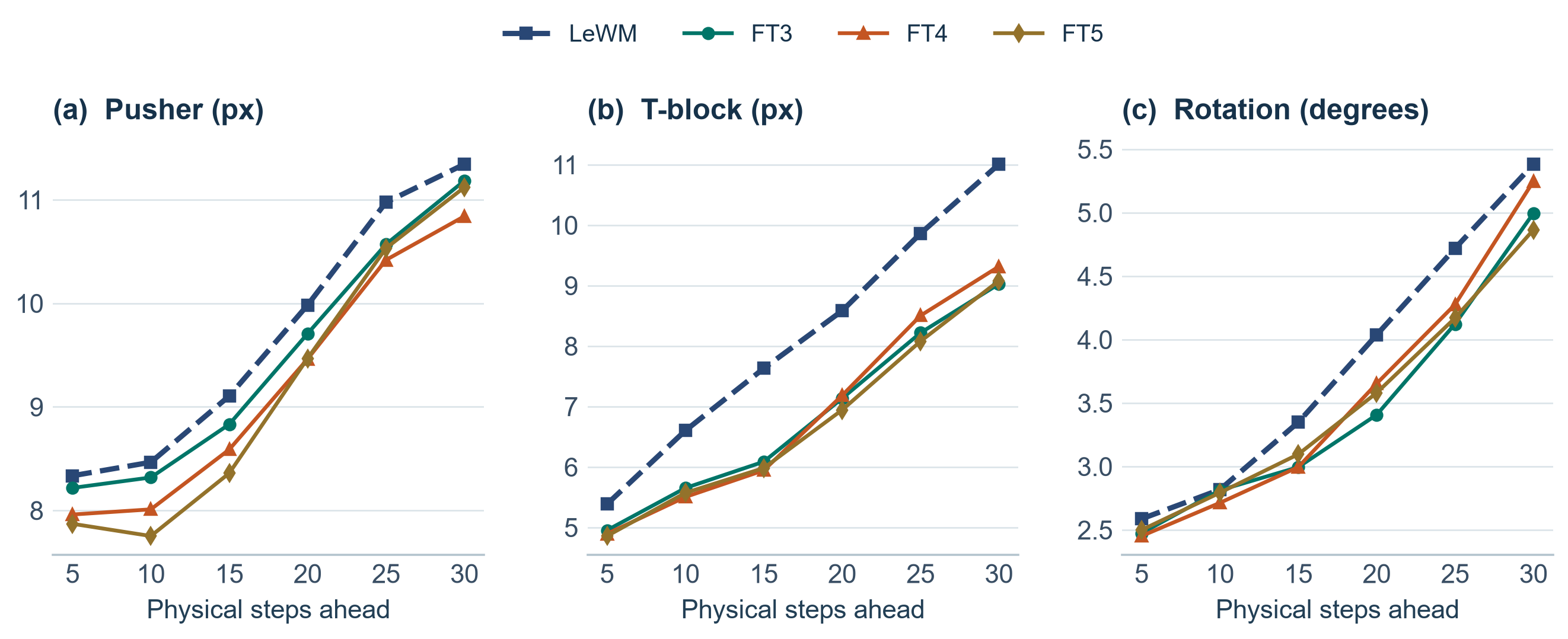}
\caption{Errors in predicted pusher position, T-block position, and T-block angle. Each point uses the same readout and the same 256 trajectories.}\label{fig:physics}\end{figure}
At both horizons, all three checkpoints have lower mean errors than LeWM for all three properties. At step 15, FT4 reduces T-block position error from 7.63 to 5.95 pixels (22.0\%). At step 30, FT3 reduces it from 11.01 to 9.03 pixels (18.0\%). The open-loop and closed-loop results together show gains in dynamics prediction and planning under a shared visual representation.
\appsection{Properties of the State Machine}

We formalize the ideal state machine, the effect of compressing its propositions, and the supervision of proposition value.

\subsection{Recursive realization of a finite derivation}\label{app:finite}

Let $M_0$ contain the initial conditions and $P$ be the target. Consider a finite derivation $q_1,q_2,\ldots,q_n=P$. The premises needed for step $i$ form a set $S_i\subseteq M_0\cup\{q_1,\ldots,q_{i-1}\}$.

\begin{proposition}[Recursive realization]
A state machine can derive $P$ in at most $n$ iterations if the following conditions hold.
\begin{enumerate}
\item The reader can retrieve $S_i$ from the current proposition space, or a representation that is equivalent for that step.
\item Given these premises and the current input, the shared generator can produce $q_i$.
\item Comparison, updating, and compression preserve access to all premises still needed later, or their equivalents.
\end{enumerate}
\end{proposition}
\begin{proof}
At the first step $S_1\subseteq M_0$, so the reader has access to the required initial conditions. By the second assumption the generator can produce $q_1$. The third assumption keeps the conditions needed later accessible in the updated space.

Suppose the machine has completed $i$ steps and retains access to the previously established premises that later steps need. Since $S_{i+1}\subseteq M_0\cup\{q_1,\ldots,q_i\}$, the reader can supply the premises for step $i+1$. The generator produces $q_{i+1}$ and the update preserves access to the remaining required conditions. By induction the machine can produce each intermediate proposition and obtain $q_n=P$.
\end{proof}
The generator's parameters stay fixed. As the proposition space changes, the same generator operates under different conditions at successive stages. The proposition gives sufficient conditions for an ideal machine to realize a given derivation. The neural implementation learns to read, generate, and update from data.

\subsection{Compression and equivalence for subsequent reasoning}\label{app:compress}

Let $M$ be the current proposition space and $C(M)$ its compressed form. Write $G_h(X,M)$ for the output after $h$ computations starting from $M$ and receiving subsequent inputs $X$.

\begin{definition}[Functional equivalence]
Fix an admissible input set $\mathcal X$, a horizon $H$, and an output distance $d$. We call $C(M)$ an $\epsilon$-equivalent compression of $M$ over this range if
\[
 d(G_h(X,M),G_h(X,C(M)))\leq\epsilon
 \quad\text{for all } X\in\mathcal X,\quad 1\leq h\leq H.
\]
When $\epsilon=0$ and $d$ is a metric, the two spaces are exactly functionally equivalent.
\end{definition}
The compressor may change the internal form of a proposition as long as the result supports the corresponding subsequent computations.

\begin{proposition}[Error under repeated compression]
Let $s_t$ include the world, the proposition space, and any other internal state that affects subsequent computation. Starting from the same state and with identical inputs, consider
\[
 s_{t+1}=T_{x_t}(s_t),\qquad \tilde s_{t+1}=\tilde T_{x_t}(\tilde s_t),
\]
where $T$ is the reference transition and $\tilde T$ includes approximate compression. Assume that for all relevant reachable states and admissible inputs $x$,
\[
 \|T_x(s)-T_x(s')\|\leq L\|s-s'\|,\qquad \|T_x(s)-\tilde T_x(s)\|\leq\delta.
\]
If the readout $R$ has Lipschitz constant at most $B$, the output error after $h$ transitions satisfies
\[
 \|R(s_h)-R(\tilde s_h)\|\leq B\delta\sum_{j=0}^{h-1}L^j.
\]
\end{proposition}
\begin{proof}
Set $e_t=\|s_t-\tilde s_t\|$. The triangle inequality gives
\[
 e_{t+1}\leq \|T_{x_t}(s_t)-T_{x_t}(\tilde s_t)\|
 +\|T_{x_t}(\tilde s_t)-\tilde T_{x_t}(\tilde s_t)\|\leq Le_t+\delta.
\]
Since $e_0=0$, repeated substitution gives $e_h\leq\delta\sum_{j=0}^{h-1}L^j$. Applying the Lipschitz condition on $R$ gives the result.
\end{proof}
For $\delta=0$ the outputs agree at every step. For $0\leq L<1$ the error is bounded by $B\delta/(1-L)$, relating local compression error to the error over an extended derivation.

\subsection{Bounds on gate perturbations and targets}\label{app:gates}

For $g\in[0,1]$, let $\delta_g=g(1-g)$ and $g^\pm=g\pm\delta_g$. With downstream errors $L^-$ and $L^+$, define
\[
 g^\star=g+\delta_g\tanh\left(\frac{L^--L^+}{\rho(L^-+L^+)+\epsilon}\right),
 \qquad \rho>0,\quad\epsilon>0.
\]
\begin{lemma}[Range and direction]
For nonnegative $L^-$ and $L^+$, $0\leq g^-\leq g^\star\leq g^+\leq 1$. If $0<g<1$, the sign of $g^\star-g$ equals the sign of $L^--L^+$.
\end{lemma}
\begin{proof}
We have $g^-=g^2$ and $g^+=1-(1-g)^2$, so $0\leq g^-\leq g\leq g^+\leq1$. Since $|\tanh z|\leq1$, the target lies between $g-\delta_g$ and $g+\delta_g$. The denominator is positive, and $\tanh$ is strictly increasing through zero. For an interior gate $\delta_g>0$, so $\operatorname{sign}(g^\star-g)=\operatorname{sign}(L^--L^+)$.
\end{proof}
The perturbation shrinks near the boundaries. The relative performance of the branches determines the direction of supervision.

\subsection{Value depends on the existing conditions}\label{app:value}

For memory $M$, new proposition $F$, update $U(M,F)$, later task $X$, and target $Y$, define
\[
 V(F\mid M,X,Y)=\mathcal L(G(M,X),Y)-\mathcal L(G(U(M,F),X),Y).
\]
\begin{proposition}[Context-dependent value]\label{prop:value}
There exist $F$, $M_1$, and $M_2$ with the same subsequent task and target for which
$V(F\mid M_1,X,Y)\ne V(F\mid M_2,X,Y)$.
\end{proposition}
\begin{proof}
Consider a binary prediction with $Y=1$. Let $F$ supply the information needed to infer this value. Let $G$ return one if $F$ or equivalent information is present and zero otherwise. Use squared error and an update that adds $F$. If $M_1$ lacks the information, the error falls from one to zero, giving $V(F\mid M_1,X,Y)=1$. If $M_2$ already contains equivalent information, both errors are zero and $V(F\mid M_2,X,Y)=0$.
\end{proof}
With finite capacity, adding a proposition may also replace or compress existing information. The comparator assesses the contribution of the entire update under the conditions at hand.

\appsection{Equivalence of Autoregressive Generation and a State Machine}\label{app:language}

An autoregressive language model can be viewed as a state machine whose intermediate conditions are discrete tokens. Given an initial input $X$, the model factorizes the conditional probability of an output sequence as
\[
 p_\theta(x_1,\ldots,x_n\mid X)=\prod_{t=1}^n p_\theta(x_t\mid X,x_{<t}).
\]
Each generated token becomes a condition available to later computation. Let $M_t$ denote the state before token $t$, including visible context, positions, and any state needed by the decoding rule. Denote the distribution induced by the model and its decoding policy together by $K_\theta(\cdot\mid M_t)$. With the original context update $U$, generation takes the form
\[
 x_t\sim K_\theta(\cdot\mid M_t),\qquad M_{t+1}=U(M_t,x_t).
\]
For greedy decoding, the kernel assigns all mass to the selected token. For random sampling, it includes the temperature transformation and the sampling rule.
\begin{table}[htbp]
\caption{Correspondence between a state machine and an autoregressive language model.}\label{tab:24}
\centering
\small\setlength{\tabcolsep}{3pt}
\begin{tabular*}{\linewidth}{@{\extracolsep{\fill}}ll@{}}
\toprule
State machine & Autoregressive language model \\
\midrule
Initial conditions & Input text and initial context \\
Reader & Attention and context processing \\
Generator & Language model with shared parameters and a decoder \\
Intermediate proposition & Generated token or intermediate text \\
Proposition space & Visible context and associated state \\
Comparator & Accept the token selected by the decoding rule \\
Write operation & Append the new token to the context \\
Compression and retention & Keep all tokens or apply the existing window update rule \\
Recursion & Invoke the same language model repeatedly \\
Stopping rule & End token or length limit \\
\bottomrule
\end{tabular*}
\end{table}

\begin{proposition}[Equivalent realization of autoregressive generation]
For a given autoregressive language model and its decoding policy, there exists a state machine using the same model parameters and writing one token at a time that assigns the same probability to every finite output sequence.
\end{proposition}
\begin{proof}
Give the two processes the same initial state $M_1$, conditional distribution $K_\theta$, update rule $U$, and stopping condition. The first-token distributions agree because the states agree. Given the same first token, the updated states agree.

Suppose the two processes have the same $M_t$ for every reachable prefix of length $t-1$. They then have the same distribution for $x_t$. Given the same $x_t$, both enter $M_{t+1}=U(M_t,x_t)$. Induction gives equality at every reachable prefix. By the chain rule the probability of each such finite prefix equals
\[
 \prod_{t=1}^n K_\theta(x_t\mid M_t)
\]
for both processes. The common stopping rule gives equal probabilities for complete outputs as well.
\end{proof}

When consecutive tokens express a complete intermediate conclusion, we can group them as $q_i$. This gives the abstraction
\[
 q_{i+1}=G_\theta(X,q_1,\ldots,q_i),\qquad M_{i+1}=M_i\oplus q_{i+1},
\]
where $\oplus$ denotes appending. Grouping preserves the original conditional dependencies between tokens within each proposition.

This construction realizes autoregressive language generation as a particular state machine. The general machine can also generate continuous propositions directly and learn how to retain, compress, and write them from their contributions to later computation.

\appsection{Architecture and training settings}\label{app:impl}
\subsection{Visual and action encoders}

We use $Z$ for the world representation (also denoted by $W$). Tables~\ref{tab:25}--\ref{tab:27} specify the independent model. In the visual encoder, two branches process the same RGB image. The main branch uses strided convolutions and residual blocks \citep{r44}. Each spatial residual block uses two $3\times3$ convolutions with channel widths $192\to48\to192$ and adds the residual with weight $0.5$. The second branch uses max pooling to preserve local detail. We concatenate the two outputs, flatten the $8\times8\times24$ tensor, apply batch normalization \citep{r45} to its 1,536 entries without a learnable affine transform, and restore the spatial layout.

\begin{table}[htbp]
\caption{Dimensions of the independently trained state machine.}\label{tab:25}
\centering
\small\setlength{\tabcolsep}{3pt}
\begin{tabular*}{\linewidth}{@{\extracolsep{\fill}}ll@{}}
\toprule
Setting & Value \\
\midrule
Input image & 224$\times$224$\times$3 \\
Spatial resolution & 8$\times$8 \\
Spatial positions $N$ & 64 \\
World dimension $d_W$ & 24 \\
Action dimension $d_U$ & 48 \\
Content dimension $d_F$ & 120 \\
Full proposition dimension $d_P$ & 192 \\
Memory groups $G$ & 3 \\
Memory dimension per position & 576 \\
Time encoding dimension & 8 \\
Internal depth $K$ & 5 \\
Rollout horizon $H$ & 5 \\
History frames & 4 \\
Internal depth for masked prediction & 2 \\
\bottomrule
\end{tabular*}
\end{table}

\begin{table}[htbp]
\caption{Visual encoder. BN denotes batch normalization. Spatial shapes are height by width by channels.}\label{tab:26}
\centering
\small\setlength{\tabcolsep}{3pt}
\begin{tabular*}{\linewidth}{@{\extracolsep{\fill}}llr@{}}
\toprule
Branch & Operation & Output \\
\midrule
Main & 7$\times$7 Conv, stride 7, BN, SiLU & 32$\times$32$\times$80 \\
Main & 3$\times$3 Conv, stride 2, BN, SiLU & 16$\times$16$\times$152 \\
Main & 3$\times$3 Conv, stride 2, BN, SiLU & 8$\times$8$\times$192 \\
Main & Spatial residual block, bottleneck 48 & 8$\times$8$\times$192 \\
Main & 1$\times$1 Conv & 8$\times$8$\times$12 \\
Local & 7$\times$7 Conv, stride 7, BN, SiLU & 32$\times$32$\times$80 \\
Local & 4$\times$4 MaxPool & 8$\times$8$\times$80 \\
Local & 1$\times$1 Conv & 8$\times$8$\times$12 \\
Merge & Channel concatenation, non-affine BN & 8$\times$8$\times$24 \\
\bottomrule
\end{tabular*}
\end{table}

A world step groups $s$ consecutive physical actions of dimension $d_a$. We standardize the action components using training statistics. The grid positions $x_i$ lie on the Cartesian product of eight equally spaced coordinates from $-1.75$ to $1.75$ on each axis. For action group $a_t$ we compute offsets and proximity features
\[
 o_{ij}=\operatorname{Proj}_j(a_t)-x_i,\qquad n_{ij}=\exp(-1.55\|o_{ij}\|_2^2).
\]
The action encoder maps the grid coordinates, standardized actions, offsets and proximity features at each position to 48 channels. The grid is fixed and requires no object coordinates from the simulator.

\begin{table}[htbp]
\caption{Action grouping, input dimensions per spatial position, and model sizes.}\label{tab:27}
\centering
\small\setlength{\tabcolsep}{3pt}
\begin{tabular*}{\linewidth}{@{\extracolsep{\fill}}lrrrrr@{}}
\toprule
Environment & Action dim. & Steps per group & Grouped dim. & Input dim. & Parameters \\
\midrule
Push-T & 2 & 3 & 6 & 17 & 1,800,784 \\
Two-Room & 2 & 5 & 10 & 27 & 1,802,772 \\
Reacher & 2 & 5 & 10 & 27 & 1,802,772 \\
Cube & 5 & 5 & 25 & 42 & 1,805,802 \\
\bottomrule
\end{tabular*}
\end{table}

\subsection{Proposition generation and memory}

The feedforward modules use SiLU \citep{r46} and layer normalization \citep{r47}. With biases included in the affine maps $L$, a residual module computes
\[
 h=\operatorname{SiLU}(L_{\rm in}(x)),\qquad
 \tilde h=h+0.5L_2(\operatorname{SiLU}(L_1(\operatorname{LN}(h)))),\qquad y=L_{\rm out}(\tilde h).
\]
\begin{table}[htbp]
\caption{Feedforward networks in the state machine.}\label{tab:28}
\centering
\small\setlength{\tabcolsep}{3pt}
\begin{tabular*}{\linewidth}{@{\extracolsep{\fill}}lrrrr@{}}
\toprule
Module & Input & Hidden & Bottleneck & Output \\
\midrule
Action encoder (Push-T) & 17 & 192 & 64 & 48 \\
Observation writer & 96 & 192 & 96 & 120 \\
Recursive writer & 848 & 336 & 160 & 120 \\
Compressor & 576 & 48 & 64 & 576 \\
Gating network & 776 & 80 & 80 & 6 \\
\bottomrule
\end{tabular*}
\end{table}

The observation writer maps $[Z_t,U_t,Z_{t+1}-Z_t]$ to 120 channels. For the recursive writer in Eq.~\eqref{eq:round}, the world, action, memory, feedback and time code occupy $24+48+576+192+8=848$ channels. At rollout position $h$ and internal round $k$, we use
\[
 e_{h,k}=[h/5,0,\sin h,\cos h,0,1,0,k/K].
\]
The world generator applies an affine map and SiLU, a $3\times3$ convolution and a spatial residual block. Its final projection produces two 24-dimensional vectors $d$ and $g$, giving $\Delta Z=d\odot\sigma(g-1)$. The model feeds $[\Delta Z,U,F]$ into the next internal round. Only the final change advances the world.

Each of the 64 positions holds three groups of 192 channels. The compressor jointly reads the 576 channels, projects them to 48 dimensions, applies a residual transformation and projects back to 576 channels followed by $\tanh$. In Eq.~\eqref{eq:memory}, the gate network adds $(1.8,0,-1.8,-1.8,0,1.8)$ to the logits for the three retention and three writing gates, respectively, before applying the sigmoid. Each scalar gate applies to all channels in its group at that location.

\subsection{Optimization and supervision}

We use AdamW \citep{r48}, which decouples weight decay from the adaptive updates of Adam \citep{r49}. At update $j$ of the first epoch with $S$ updates, the learning rate is
\[
 \eta_j=6\times10^{-4}\min(j/150,1)\,[0.55+0.45\cos(\pi j/S)].
\]
The second epoch uses a cosine schedule with a base rate of $6\times10^{-5}$. The visual encoder uses $0.15$ times the corresponding rate. We update the target encoder as $\xi\leftarrow0.996\xi+0.004\phi$.

\begin{table}[htbp]
\caption{Hyperparameters for independent training.}\label{tab:29}
\centering
\small\setlength{\tabcolsep}{3pt}
\begin{tabular*}{\linewidth}{@{\extracolsep{\fill}}ll@{}}
\toprule
Hyperparameter & Value \\
\midrule
Optimizer & AdamW \\
Batch size & 128 \\
Base learning rate & $6\times 10^{-4}$ \\
Visual encoder rate multiplier & 0.15 \\
AdamW $(\beta_1,\beta_2)$ & 0.9, 0.98 \\
Weight decay & 0.02 \\
Gradient norm clipping & 1.0 \\
Warmup & 150 steps \\
Schedule & Cosine annealing \\
EMA update coefficient & 0.004 \\
Training seed & 3072 \\
Prediction horizon & 5 \\
Internal rounds & 5 \\
Prediction loss weight & 1.0 \\
Masked prediction weight & 0.3 \\
Hinge loss weight & 0.5 \\
Gate imitation weight & 0.25 \\
Relative margin & 0.02 \\
Gate temperature $\rho$ & 0.03 \\
Stabilizer $\epsilon$ & $10^{-6}$ \\
\bottomrule
\end{tabular*}
\end{table}

The prediction term averages the mean squared errors over five world steps. For each sample we select one of the first four writes and compare next-step prediction errors under the two memories. The hinge term uses $[\writeerr-0.98\,\sg(\hold)]_+$. For each gate we separately test both perturbations in Eq.~\eqref{eq:gate}. Spatial positions share the direction of adjustment for that gate within a sample. Their current gate values determine the local adjustment magnitudes. We detach the inputs to the gate network for the imitation term so that this term updates only the gate network.

For masked prediction \citep{r28,r29}, we choose positions $\ell<m<r$ from nine successive world states, with $m-\ell$ and $r-m$ each between one and three. The two endpoints, intervening actions and relative times initialize a temporary proposition space. Starting from a linear interpolation between the endpoint representations, the machine uses two internal rounds to predict the missing representation. We compute its mean squared error against the stop-gradient target. The task shares the core parameters with forward prediction and keeps its temporary memory separate. The total loss is
\[
 \mathcal L=\mathcal L_{\rm pred}+0.3\mathcal L_{\rm mask}
 +0.5\mathcal L_{\rm hinge}+0.25\mathcal L_{\rm imitate}.
\]

\subsection{Long histories and memory calibration}

Four observations give three observed transitions. In 601,726 of the 1,589,802 Push-T training windows we also read five earlier observations, extending the history from 9 to 24 physical steps. For each group $g$ we compute the root mean square over locations and channels and rescale the long history,
\[
 R(X)=\sqrt{\max\left(\operatorname{mean}_{i,c}X_{ic}^2,10^{-16}\right)},\qquad
 \widetilde M_{\rm long}^{g}=M_{\rm long}^{g}\frac{R(M_{\rm short}^{g})}{R(M_{\rm long}^{g})}.
\]
This preserves the direction of the long-history representation. Before the second planning round, we assimilate the new observations into the existing memory and apply the same calibration with the latest four observations.

\subsection{Planning budgets}

We minimize the mean squared distance from the predicted endpoint to the online encoding of the goal. Each plan uses 30 CEM iterations, 300 candidates per iteration and 30 elites. Table~\ref{tab:30} gives the budgets for the independent model. On Push-T the state machine uses five groups of three physical actions. LeWM uses three groups of five, giving both a horizon of 15 physical steps.
\begin{table}[htbp]
\caption{Planning budgets for the four environments.}\label{tab:30}
\centering
\small\setlength{\tabcolsep}{3pt}
\begin{tabular*}{\linewidth}{@{\extracolsep{\fill}}lrrrr@{}}
\toprule
Setting & Push-T & Two-Room & Reacher & Cube \\
\midrule
Candidates per iteration & 300 & 300 & 300 & 300 \\
Elites & 30 & 30 & 30 & 30 \\
CEM iterations & 30 & 30 & 30 & 30 \\
Physical steps per plan & 15 & 25 & 25 & 25 \\
World steps per plan & 5 & 5 & 5 & 5 \\
Candidates per plan & 9,000 & 9,000 & 9,000 & 9,000 \\
Maximum planning rounds & 2 & 2 & 2 & 2 \\
Interaction budget & 30 & 50 & 50 & 50 \\
\bottomrule
\end{tabular*}
\end{table}

\subsection{Parameter-matched predictor on frozen LeWM representations}\label{app:frozen}

The official Push-T checkpoint has 5,501,376 visual encoder parameters, 156,206 action encoder parameters, 10,791,360 dynamics parameters and 792,768 parameters in each of its two projection heads. We replace the dynamics module with an equally sized state machine, retaining 18,034,478 total parameters.

\begin{table}[htbp]
\caption{Architecture of the predictor with frozen LeWM representations.}\label{tab:31}
\centering
\small\setlength{\tabcolsep}{3pt}
\begin{tabular*}{\linewidth}{@{\extracolsep{\fill}}ll@{}}
\toprule
Component & Setting \\
\midrule
World dimension & 192 \\
Action dimension & 192 \\
Context width & 384 \\
Context length & 3 \\
Transformer layers & 4 \\
Attention heads & 6 \\
Feedforward width & 1,536 \\
Activation & GELU \\
Dropout & 0.1 \\
Proposition content dimension & 192 \\
Memory groups & 3 \\
Internal rounds & 5 \\
Writer & $1352\to 1544\to 192$ \\
World generator & $576\to 1024\to 192$ \\
Compressor & $576\to 184\to 576$ \\
Gating network & $768\to 198\to 6$ \\
\bottomrule
\end{tabular*}
\end{table}

A causal Transformer processes up to three concatenated world and action embeddings to produce context $c_t$. Each action embedding covers five physical steps. We initialize $F^0=\Delta Z^0=0$ and use four sine-cosine pairs to encode the internal round. The updates are
\[
 F^k=\operatorname{Writer}(c_t,M_t,F^{k-1},\Delta Z^{k-1},e_k),\qquad
 \Delta Z^k=\operatorname{Generator}(c_t,F^k).
\]
After five rounds we update the three memory groups and apply the frozen prediction projection to $Z_t+\Delta Z^5$.

\begin{table}[htbp]
\caption{Fine-tuning with shared representations.}\label{tab:32}
\centering
\small\setlength{\tabcolsep}{3pt}
\begin{tabular*}{\linewidth}{@{\extracolsep{\fill}}ll@{}}
\toprule
Hyperparameter & Value \\
\midrule
Trainable parameters & 10,791,360 \\
Frozen parameters & 7,243,118 \\
Training windows & 782,605 \\
Transitions per window & 6 \\
Physical steps per world step & 5 \\
Batch size & 64 \\
Updates per epoch & 12,229 \\
Fine-tuning epochs & 5 \\
Optimizer & AdamW \\
Learning rate & $5\times 10^{-5}$ \\
Weight decay & 0.001 \\
Gradient norm clipping & 1.0 \\
Objective & Next-state MSE \\
\bottomrule
\end{tabular*}
\end{table}

The predictor comes from a separate ten-epoch pretraining run. During fine-tuning we feed the frozen representations of real observations at each of six successive transitions, propagate memory, and average the next-state losses. We save a checkpoint after each epoch. For open-loop evaluation we start with three observed frames and then feed predictions back to evaluate horizons from 5 to 30 physical steps.

\appsection{Datasets and evaluation protocol}\label{app:data}
\begingroup\small\setlength{\intextsep}{7pt}\subsection{Training windows}

We follow the public window indexing and split procedure with seed 3072. We then select windows that supply the history and prediction spans of the state machine. We retain the final partial batch. Table~\ref{tab:33} reports counts before and after this selection. The goal-conditioned value-learning baselines GCIQL and GCIVL use advantage-weighted regression \citep{r13,r37}.
\begin{table}[htbp]
\caption{Raw window counts, split sizes, usable training windows and optimization steps per epoch.}\label{tab:33}
\centering
\small\setlength{\tabcolsep}{3pt}
\begin{tabular*}{\linewidth}{@{\extracolsep{\fill}}lrrrrr@{}}
\toprule
Environment & Total & Training & Validation & Usable & Steps/epoch \\
\midrule
Push-T & 1,981,721 & 1,783,549 & 198,172 & 1,589,802 & 12,421 \\
Two-Room & 730,809 & 657,729 & 73,080 & 422,872 & 3,304 \\
Reacher & 1,820,000 & 1,638,001 & 181,999 & 1,402,597 & 10,958 \\
Cube & 1,820,000 & 1,638,001 & 181,999 & 1,402,597 & 10,958 \\
\bottomrule
\end{tabular*}
\end{table}

\subsection{Original and generalization tasks}

The original tasks follow the archived evaluation configurations. Some start and goal states come from training trajectories. For generalization we construct a separate set of 100 tasks per environment and fix the start and goal of each task before evaluation. The planners receive the same available history and goal. Actions used to construct a reachable goal remain hidden.

\begin{table}[htbp]
\caption{Task counts, interaction budgets and success criteria.}\label{tab:34}
\centering
\small\setlength{\tabcolsep}{3pt}
\begin{tabular*}{\linewidth}{@{\extracolsep{\fill}}lrrrl@{}}
\toprule
Environment & Original & New & Step limit & Success criterion \\
\midrule
Push-T & 100 & 100 & 30 & Position and angle thresholds met jointly \\
Two-Room & 100 & 100 & 50 & Goal distance $<16$ px \\
Reacher & 50 & 100 & 50 & Both joint errors $<0.05$ \\
Cube & 50 & 100 & 50 & 3D goal distance $\leq 0.04$ m \\
\bottomrule
\end{tabular*}
\end{table}

\textbf{Push-T.} We use 100 consecutive, predetermined seeds and set the goal 15 physical steps after the starting observation. In 36 tasks the block must move at least 90 pixels. The Euclidean error of the concatenated pusher and block positions in $\mathbb R^4$ must be below 20 pixels and the wrapped angular error below $\pi/9$ at the same step.

\textbf{Two-Room.} We take steps 15 and 40 of noisy expert trajectories as the start and goal. The endpoints are at least 32 pixels apart and each lies at least 10 pixels from the dividing wall. Fifty tasks stay in the same room and fifty cross between rooms.

\textbf{Reacher.} From random initial conditions we generate continuous actions, record the observation after 15 steps and take the goal 24 steps later. We exclude tasks already solved at the start.

\textbf{Cube.} We use the single-cube random environment in OGBench. The controller generates at least 15 steps of history and a reachable goal 24 physical steps later. We exclude initially solved pairs.

\subsection{Scoring}

A task succeeds if the environment criterion is met at least once within its interaction budget. For $n$ tasks and budget $B$ the success rate is $n^{-1}\sum_{i=1}^n\max_{1\leq t\leq B}\mathbf1\{\text{success at }(i,t)\}$. We weight the four environments equally when computing the mean.

\subsection{Observation history in LeWM}\label{app:history}
We compare LeWM with a single frame, no preceding actions and no history carried across planning rounds against LeWM with observation history, holding the other settings fixed. On Reacher, history improves success by 20 percentage points on the original tasks and 18 on the generalization tasks. It adds five points on Push-T generalization. Table~\ref{tab:1} uses the history setting.
\begin{table}[htbp]
\caption{LeWM success with one frame and with observation history.}\label{tab:35}
\centering
\small\setlength{\tabcolsep}{3pt}
\begin{tabular*}{\linewidth}{@{\extracolsep{\fill}}lrrrr@{}}
\toprule
Environment & Orig., one frame & Orig., history & New, one frame & New, history \\
\midrule
Push-T & 98\% & 96\% & 72\% & 77\% \\
Two-Room & 82\% & 84\% & 49\% & 48\% \\
Reacher & 80\% & 100\% & 79\% & 97\% \\
Cube & 78\% & 78\% & 42\% & 41\% \\
\bottomrule
\end{tabular*}
\end{table}
\par\endgroup

\appsection{Model size, depth and evaluation hardware}
\subsection{Width and depth on Push-T}

The deeper model allocates 523,792 parameters to additional residual transformations. Its total differs from that of the wider model by only 368 parameters. On the RTX 4090 D, their generalization scores differ by one point after 6,000 steps and by 15 points after the full 12,421 steps. On the laptop GPU the full-epoch difference is 26 points.
\begin{table}[htbp]
\caption{Widths and internal recursion depths of the Push-T models.}\label{tab:36}
\centering
\small\setlength{\tabcolsep}{3pt}
\begin{tabular*}{\linewidth}{@{\extracolsep{\fill}}lrrrrrr@{}}
\toprule
Model & Parameters & $d_W$ & $d_U$ & $d_F$ & $d_P$ & $K$ \\
\midrule
Base (0.9M) & 912,198 & 20 & 40 & 100 & 160 & 4 \\
Wide (1.8M) & 1,800,416 & 28 & 56 & 140 & 224 & 5 \\
Deep (1.8M) & 1,800,784 & 24 & 48 & 120 & 192 & 5 \\
\bottomrule
\end{tabular*}
\end{table}

\begin{table}[htbp]
\caption{Push-T generalization success by GPU and optimization step. The 5060 is the laptop GPU.}\label{tab:37}
\centering
\small\setlength{\tabcolsep}{3pt}
\begin{tabular*}{\linewidth}{@{\extracolsep{\fill}}lrrrr@{}}
\toprule
Model & 4090 D, 6k & 4090 D, 12,421 & 5060, 6k & 5060, 12,421 \\
\midrule
Base (0.9M) & 55\% & 52\% & 53\% & 47\% \\
Wide (1.8M) & 58\% & 54\% & 49\% & 50\% \\
Deep (1.8M) & 59\% & 69\% & 56\% & 76\% \\
\bottomrule
\end{tabular*}
\end{table}

\clearpage\subsection{Smaller state machine}

The 0.9M model uses four internal rounds and three memory groups. After one epoch its mean generalization success is 76.75\%. Moving to the deeper 1.8M model improves Push-T by 17 points and Cube by five.
\begin{table}[htbp]
\caption{Success by model size. A dash indicates an unavailable result.}\label{tab:38}
\centering
\small\setlength{\tabcolsep}{3pt}
\begin{tabular*}{\linewidth}{@{\extracolsep{\fill}}lrrrr@{}}
\toprule
Environment & Orig., 0.9M & Orig., 1.8M & New, 0.9M & New, 1.8M \\
\midrule
Push-T & --- & 86\% & 52\% & 69\% \\
Two-Room & 100\% & 99\% & 85\% & 84\% \\
Reacher & 92\% & 90\% & 93\% & 93\% \\
Cube & 80\% & 90\% & 77\% & 82\% \\
Mean & --- & --- & 76.75\% & 82.00\% \\
\bottomrule
\end{tabular*}
\end{table}

\subsection{Device-specific results}\label{app:devices}

With fixed checkpoints and tasks, the Push-T difference between the state machine and LeWM changes from $-8$ to $+5$ percentage points for E1 and from $-4$ to $+4$ for E2 when moving from the RTX 4090 D to the RTX 5060 Laptop GPU. Small numerical differences across platforms \citep{r43} could change membership near the CEM elite cutoff and hence later sampling distributions. We report each comparison on its own hardware. The four-environment evaluation uses EGL rendering on Reacher.
\begin{table}[htbp]
\caption{Success on the same generalization tasks with the same checkpoints across devices.}\label{tab:39}
\centering
\small\setlength{\tabcolsep}{3pt}
\begin{tabular*}{\linewidth}{@{\extracolsep{\fill}}llrr@{}}
\toprule
Environment & Model & RTX 4090 D & RTX 5060 Laptop \\
\midrule
Push-T & LeWM & 77\% & 71\% \\
Push-T & SM E1 & 69\% & 76\% \\
Push-T & SM E2 & 73\% & 75\% \\
Two-Room & LeWM & 48\% & 50\% \\
Two-Room & SM E2 & 87\% & 88\% \\
\bottomrule
\end{tabular*}
\end{table}

\begin{table}[htbp]
\caption{Evaluation hardware and matched Push-T baselines for each experiment.}\label{tab:40}
\centering
\small\setlength{\tabcolsep}{3pt}
\begin{tabular*}{\linewidth}{@{\extracolsep{\fill}}lllr@{}}
\toprule
Experiment & GPU & Model & Push-T success \\
\midrule
Four environments & RTX 4090 D & SM E1 & 69\% \\
Four environments & RTX 4090 D & SM E2 & 73\% \\
Four environments & RTX 4090 D & LeWM & 77\% \\
Push-T ablations & RTX 5090 & SM A0 & 73\% \\
Proposition interventions & RTX 4090 D & Full model & 69\% \\
Width and depth & RTX 5060 Laptop & SM E1 & 76\% \\
Shared representation & RTX 4090 D & LeWM & 76\% \\
Shared representation & RTX 4090 D & SM FT3 & 88\% \\
\bottomrule
\end{tabular*}
\end{table}

\appsection{Paired robot-arm trajectories on Cube}\label{app:cube}

\begin{figure}[htbp]\centering
\includegraphics[width=.97\linewidth]{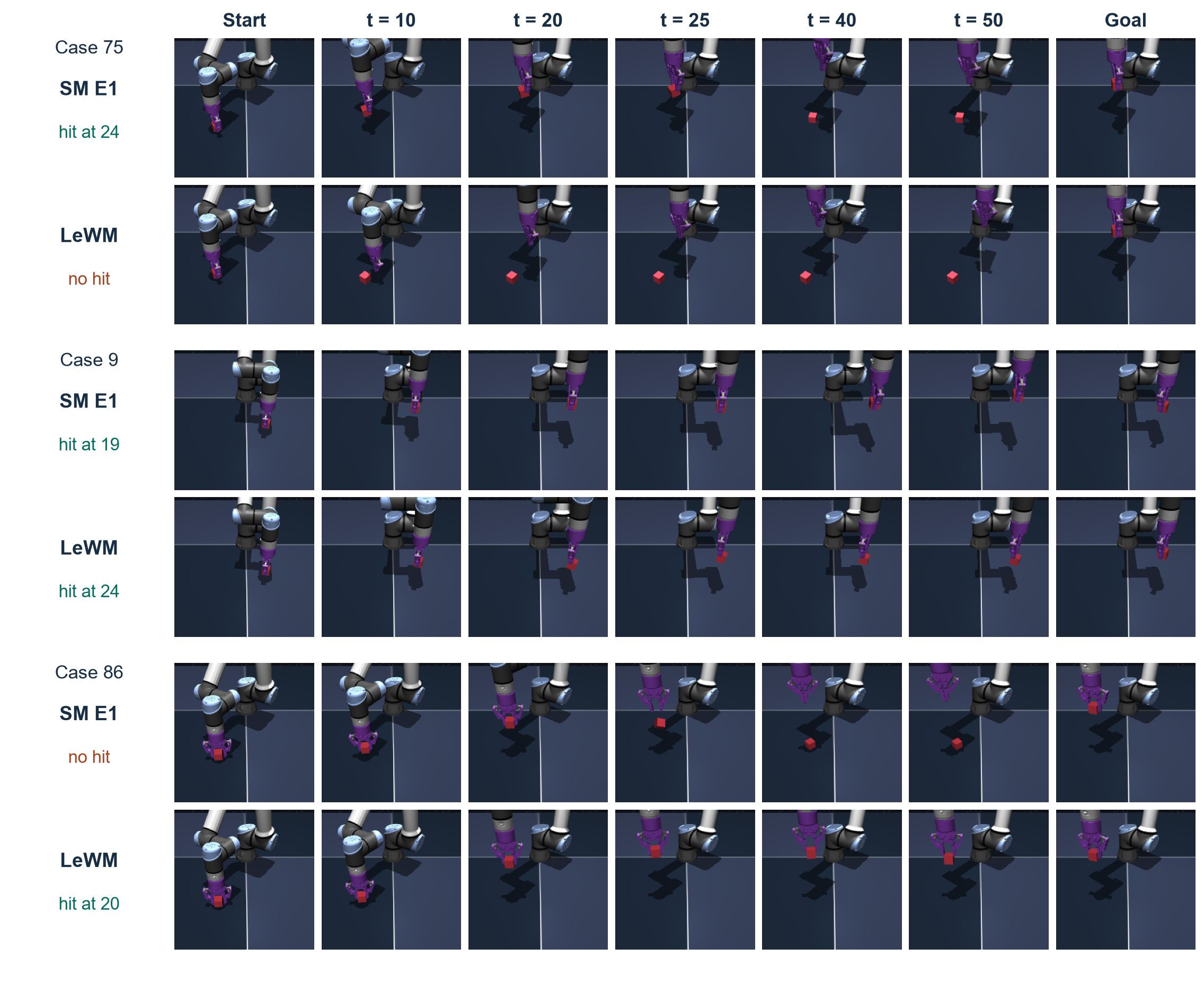}
\caption{Matched Cube rollouts from the generalization evaluation. Each pair begins with the same scene and shares the goal at right. Columns show physical steps at the same times for both models. The frames are simulator renderings of the recorded states along the executed trajectories.}\label{fig:cubeexamples}\end{figure}

Of the 100 generalization tasks, both models succeed on 39, only the one-epoch state machine succeeds on 43, only LeWM succeeds on two, and neither succeeds on 16. This gives 82 successes for the state machine and 41 for LeWM. Figure~\ref{fig:cubeexamples} shows the three groups in which at least one model succeeds. Within each group we sort by initial cube-to-goal distance and choose the upper median case.

In case 75 the state machine first brings the cube within 4 cm of the target at step 24. In case 9 both models reach the target, at steps 19 and 24 respectively. In case 86 only LeWM reaches it, at step 20. A frame after the first hit may show the cube outside the target region again. This is why a single final image cannot recover the success rate in Table~\ref{tab:1}.

\appsection{Loss ablations on Two-Room}\label{app:loss}
We keep the architecture and the weights of the remaining loss terms fixed. Each variant trains for one epoch. We use the same 100 original tasks and 100 generalization tasks for every row. New R1 counts generalization tasks solved within the first 25 physical steps. New final counts tasks solved within 50 steps.

\begin{table}[htbp]
\caption{Two-Room success by training objective. The identifiers in this appendix refer to Two-Room. C4 reuses the run without comparator supervision.}\label{tab:L1}
\centering\small
\begin{tabular*}{\linewidth}{@{\extracolsep{\fill}}lrrrrrrr@{}}
\toprule
ID & Pred & Mask & Hinge & Imitate & Original & New R1 & New final \\
\midrule
A0 & Yes & Yes & Yes & Yes & 99\% & 80\% & 84\% \\
C1 & Yes & --- & Yes & Yes & 100\% & 82\% & 83\% \\
C2 & Yes & Yes & --- & Yes & 100\% & 80\% & 85\% \\
C3 & Yes & Yes & Yes & --- & 100\% & 82\% & 82\% \\
C4 & Yes & Yes & --- & --- & 100\% & 79\% & 82\% \\
C5 & Yes & --- & --- & --- & 100\% & 80\% & 82\% \\
\bottomrule
\end{tabular*}
\end{table}

C5 retains proposition generation, recursion, compression and dynamic gates. All trainable modules learn from the same five-step prediction loss. C5 solves 82 generalization tasks after one epoch and 84 after two. The full objective solves 84 and 87, respectively. The highest one-epoch score in Table~\ref{tab:L1} is 85 for C2, which omits the hinge term.

\begin{table}[htbp]
\caption{Prediction alone and the full objective on Two-Room. LeWM uses its official weights with observation history.}\label{tab:L2}
\centering\small
\begin{tabular*}{\linewidth}{@{\extracolsep{\fill}}lrrrr@{}}
\toprule
Model & Epoch & Original & New R1 & New final \\
\midrule
LeWM & Official & 84\% & 35\% & 48\% \\
\midrule
Prediction only & 1 & 100\% & 80\% & 82\% \\
Full objective & 1 & 99\% & 80\% & 84\% \\
Prediction only & 2 & 100\% & 83\% & 84\% \\
Full objective & 2 & 99\% & 87\% & 87\% \\
\bottomrule
\end{tabular*}
\end{table}

\end{document}